\pdfoutput=1
\RequirePackage{fix-cm}%
\documentclass[a4paper,11pt]{article}
\usepackage[T1]{fontenc}
\usepackage[english]{babel}
\usepackage{mathpazo}
\usepackage[a4paper,left=25mm,right=25mm,top=24mm,bottom=26mm,footskip=14mm]{geometry}
\usepackage{microtype,graphicx,booktabs,dcolumn,enumitem,subcaption,multirow}
\usepackage{placeins,needspace,etoolbox,hyphenat,titlesec}
\usepackage[most]{tcolorbox}
\usepackage{natbib}
\definecolor{spabg}{HTML}{F0F0F8}
\definecolor{spatheme}{HTML}{696FAD}
\definecolor{spalight}{HTML}{718493}
\definecolor{take}{HTML}{5E77D6}
\colorlet{findingbg}{spabg!65!white}
\definecolor{findingframe}{HTML}{CFD9F3}
\colorlet{accentink}{take!65!black}
\newcommand{\reportAccent}[1]{\textcolor{accentink}{\textbf{#1}}}
\usepackage[colorlinks=true,allcolors=spatheme]{hyperref}
\usepackage[noabbrev,nameinlink]{cleveref}
\newcommand{\efeTable}[2]{#1}
\setcitestyle{numbers,square,citesep={,}} %
\usepackage{amsmath,amssymb,mathtools,amsthm}
\usepackage{float,wrapfig}
\usepackage{array,tabularx,colortbl}
\usepackage{tikz}
\usetikzlibrary{positioning,fit}
\usepackage{pgfplots}
\pgfplotsset{compat=1.18}
\usepgfplotslibrary{groupplots}
\definecolor{figRobo}{HTML}{216AA6}
\definecolor{figCodex}{HTML}{AF4824}
\definecolor{figClaude}{HTML}{A63465}
\definecolor{figPi}{HTML}{90600A}
\definecolor{figAntigravity}{HTML}{775035}
\definecolor{figAstraSixThree}{HTML}{254E66}
\definecolor{figAstra}{HTML}{4663A8}
\definecolor{figTerra}{HTML}{4A5950}
\definecolor{figOpus}{HTML}{853854}
\definecolor{figSonnet}{HTML}{734E64}
\definecolor{figQwen}{HTML}{715832}
\definecolor{figSol}{HTML}{1A3A78}
\definecolor{figGemini}{HTML}{6A4A8F}
\definecolor{figControl}{HTML}{53606B}
\definecolor{figVariant}{HTML}{08796F}
\definecolor{figEarly}{HTML}{CBD7DC}
\definecolor{figLate}{HTML}{36505C}
\definecolor{figInk}{HTML}{0F141A}
\definecolor{figLabel}{HTML}{3C4043}
\definecolor{figMuted}{HTML}{5A636B}
\definecolor{figAxis}{HTML}{80878F}
\definecolor{figRule}{HTML}{B3BEC6}
\definecolor{figGrid}{HTML}{DFE2E5}
\definecolor{figField}{HTML}{F2F4F6}
\definecolor{figWalk}{HTML}{C2DBDF}
\definecolor{figTurn}{HTML}{50849B}
\definecolor{figSit}{HTML}{C28B30}
\definecolor{figStop}{HTML}{182732}
\definecolor{figTimeout}{HTML}{A53C48}
\definecolor{figWrong}{HTML}{655384}
\definecolor{figTruncated}{HTML}{3C717D}
\definecolor{figIdle}{HTML}{E5C481}

\newcommand{\figHeadingSize}{9.4}
\newcommand{\figLabelSize}{8.25}

\pdfmapline{+efeRegular Inter18pt-Regular "ECEncoding ReEncodeFont" <ec.enc <figures/overview_efe/fonts/Inter_18pt-Regular.ttf}
\pdfmapline{+efeSemiBold Inter18pt-SemiBold "ECEncoding ReEncodeFont" <ec.enc <figures/overview_efe/fonts/Inter_18pt-SemiBold.ttf}
\DeclareFontFamily{T1}{efe}{}
\DeclareFontShape{T1}{efe}{m}{n}{<->figures/overview_efe/fonts/efeRegular}{}
\DeclareFontShape{T1}{efe}{b}{n}{<->figures/overview_efe/fonts/efeSemiBold}{}
\DeclareFontShape{T1}{efe}{bx}{n}{<->ssub*efe/b/n}{}
\newcommand{\figFont}[2]{\fontfamily{efe}\fontseries{m}\fontsize{#1bp}{#2bp}\selectfont}
\newcommand{\figHeading}{\figFont{\figHeadingSize}{11}\bfseries}
\newcommand{\figLabel}{\figFont{\figLabelSize}{10}}
\newcommand{\figTitle}{\figHeading\color{figInk}}
\newcommand{\figNote}{\figLabel\color{figMuted}}

\definecolor{vizblue}{HTML}{2A78D6}
\definecolor{vizorange}{HTML}{EB6834}
\definecolor{vizaqua}{HTML}{1BAF7A}
\definecolor{vizyellow}{HTML}{EDA100}
\definecolor{vizred}{HTML}{E34948}
\definecolor{vizviolet}{HTML}{6250D6}
\definecolor{vizgreen}{HTML}{008300}
\definecolor{vizmagenta}{HTML}{E87BA4}
\usepackage{listings}
\theoremstyle{plain}

\theoremstyle{definition}

\providecommand{\efeTable}[2]{#2}
\efeTable{\newcolumntype{N}{r}\newcolumntype{G}{>{\bfseries}l}}%
         {\newcolumntype{N}{c}\newcolumntype{G}{l}}
\newcommand{\tblhead}[1]{#1}
\newcommand{\tblfocus}[1]{\efeTable{\reportAccent{#1}}{#1}}
\efeTable{\newcolumntype{F}[1]{>{\columncolor{spabg}}#1}}{\newcolumntype{F}[1]{#1}}

\newcommand{\tblendpad}{\efeTable{\hspace{\tabcolsep}}{}}
\newcommand{\trialmetrics}{Requests & Delay (min) & Cost (\$)}
\newcommand{\compactmetrics}{\tblhead{Req.} & \tblhead{Min} & \tblhead{\efeTable{USD}{\$}}}
\newcommand{\ratehead}[1]{\efeTable{\multicolumn{2}{l}{\tblhead{#1}}}{\multicolumn{2}{c}{#1}}}
\newcommand{\focusratehead}[1]{%
  \efeTable{\multicolumn{2}{>{\columncolor{spabg}[2\tabcolsep][\tabcolsep]}l}{\tblhead{#1}}}{\ratehead{#1}}}
\newcommand{\benchmarkrates}{%
  \ratehead{RoboDojo} & \ratehead{RoboCasa365} & \ratehead{HumanCLAW} &
  \ratehead{HumanoidBench} & \focusratehead{Overall}}

\newcommand{\up}[1]{{\scriptsize(+#1)}}
\newcommand{\dn}[1]{{\scriptsize($-$#1)}}
\newcommand{\nc}{{\scriptsize(0)}}
\newcolumntype{S}{r@{\extracolsep{0pt}\,}l@{\extracolsep{\fill}\hspace{\tabcolsep}}}

\efeTable{\newcolumntype{V}{%
  >{\columncolor{spabg}[\tabcolsep][.1em]}r@{\extracolsep{0pt}\,}%
  >{\columncolor{spabg}[.1em][\tabcolsep]}l@{\extracolsep{\fill}\hspace{\tabcolsep}}}}%
  {\newcolumntype{V}{S}}

\ExplSyntaxOn
\cs_new_protected:Npn \robopi_bib_model:w \$ #1 \$ {
  \str_case:nnF {#1} {
    {\textbackslash{}pi\_0} {$\pi\sb{0}$}
    {\textbackslash{}pi\_\textbraceleft{}0.5\textbraceright{}} {$\pi\sb{0.5}$}
    {\textbackslash{}pi\textasciicircum{}\textbraceleft{}*\textbraceright{}
      \_\textbraceleft{}0.6\textbraceright{}} {$\pi^{*}\sb{0.6}$}
    {\textbraceleft{}\textbackslash{}pi\textbraceright{}
      \_\textbraceleft{}0.7\textbraceright{}} {$\pi\sb{0.7}$}
  } {\$#1\$}
}
\AddToHook{cmd/thebibliography/after}{
  \cs_set_eq:NN \robopi_newblock: \newblock
  \cs_set_protected:Npn \newblock {
    \robopi_newblock: \relax
    \peek_meaning:NT \$ {
      \peek_regex:nT { \c{\$} \c{textbackslash|textbraceleft} .{1,32} \c{\$} }
        { \robopi_bib_model:w }
    }
  }
}
\ExplSyntaxOff

\definecolor{revisionblue}{HTML}{1656A6}
\newcommand{\revision}[1]{{\color{revisionblue}#1}}
\newenvironment{revisionblock}{\begingroup\color{revisionblue}}{\par\endgroup}
\newcommand{\panelref}[2]{\hyperref[#1]{\ref*{#1}#2}}

\NewCommandCopy{\originalcolor}{\color}
\newcommand{\cleaninput}[1]{%
  \begingroup
  \RenewDocumentCommand{\color}{o m}{%
    \IfNoValueTF{##1}{\originalcolor{##2}}{%
      \ifstrequal{##2}{A32238}{\originalcolor{black}}{\originalcolor[##1]{##2}}}}%
  \input{#1}%
  \endgroup}

\titleformat{\section}{\fontsize{13}{16}\selectfont\bfseries}{\thesection.}{.55em}{}
\titleformat{\subsection}[hang]{\normalfont\fontsize{11.6}{14}\selectfont\bfseries}{\thesubsection.}{.5em}{}
\titleformat{\paragraph}[runin]{\bfseries}{}{0pt}{}
\titlespacing*{\section}{0pt}{13pt plus 2pt minus 2pt}{6pt}
\titlespacing*{\subsection}{0pt}{10pt plus 2pt minus 2pt}{5pt}
\titlespacing{\paragraph}{0pt}{4pt plus 1pt}{.42em}
\newcommand{\reportprose}{%
  \setlength{\parfillskip}{0pt plus .75\linewidth}%
  \finalhyphendemerits=100000\relax}
\newcommand{\reportcompacttext}{%
  \setlength{\parfillskip}{0pt plus .5\linewidth}%
  \setlength{\rightskip}{0pt plus 1em}%
  \finalhyphendemerits=100000\relax}
\reportprose
\AddToHook{cmd/thebibliography/after}{%
  \reportcompacttext
  \setlength{\rightskip}{0pt plus 1fil}}

\DeclareCaptionLabelSeparator{stroke}{\enspace\textbar\enspace}
\DeclareCaptionFont{reportcaption}{\fontsize{9.5}{11.6}\selectfont\reportcompacttext}
\renewcommand{\tblhead}[1]{\textbf{#1}}
\renewcommand{\trialmetrics}{\compactmetrics}
\AtBeginEnvironment{table}{%
  \let\small\datatext
  \setlength{\heavyrulewidth}{.75pt}%
  \setlength{\lightrulewidth}{.45pt}%
  \setlength{\cmidrulewidth}{.35pt}%
  \setlength{\aboverulesep}{2pt}%
  \setlength{\belowrulesep}{2pt}%
  \setlength{\tabcolsep}{2.5pt}%
  \renewcommand{\up}[1]{(+#1)}%
  \renewcommand{\dn}[1]{(\textminus#1)}%
  \renewcommand{\nc}{(0)}%
  \appto\raggedright{%
    \hyphenpenalty=10000
    \exhyphenpenalty=10000
    \setlength{\rightskip}{0pt plus .5\hsize}%
    \setlength{\parfillskip}{0pt}}}
\AtBeginEnvironment{figure}{%
  \renewcommand{\footnotesize}{\fontsize{7.65}{9.2}\selectfont}%
  }

\newcommand{\resultcaption}[2]{%
  \AddToHookNext{env/#1/begin}{%
    \NewCommandCopy{\savedresultcaption}{\caption}%
    \RenewDocumentCommand{\caption}{m}{\savedresultcaption{#2}}}}

\newcommand{\resultheadingstyle}{%
  \titleformat{\subsubsection}[hang]
    {\normalfont\normalsize\bfseries}
    {\thesubsubsection.}{.5em}{}%
  \titlespacing*{\subsection}{0pt}{9pt plus 1pt minus 1pt}{4pt}%
  \titlespacing*{\subsubsection}{0pt}{7pt plus 1pt minus 1pt}{3pt}%
  \setlength{\intextsep}{6pt plus 1pt minus 1pt}%
  \setlength{\textfloatsep}{8pt plus 1pt minus 1pt}%
  \setlength{\parskip}{2.4pt plus 1pt minus 1pt}}

\newenvironment{findings}[3]{%
  \begin{tcolorbox}[enhanced,colback=findingbg,colframe=findingframe,boxrule=.5pt,arc=1.6mm,
    borderline west={2pt}{0pt}{take},left=9pt,right=8pt,bottom=5pt,top=9pt,boxsep=2pt,
    before skip=8pt,after skip=6pt,
    title={Finding~#1\enspace\textbar\enspace #2},fonttitle=\normalsize\bfseries,coltitle=white,
    attach boxed title to top left={xshift=9pt,yshift*=-\tcboxedtitleheight/2},
    boxed title style={colback=take,frame hidden,arc=1mm,left=5pt,right=5pt,boxsep=2pt,top=1pt,bottom=1pt}]
    \normalsize\raggedright\noindent\reportAccent{#3}\par
    \begin{itemize}[leftmargin=12pt,labelsep=4pt,topsep=2pt,partopsep=0pt,parsep=0pt,itemsep=2pt]}
  {\end{itemize}\end{tcolorbox}}

\usepackage{fontawesome5}
\DeclareRobustCommand{\setupedit}[1]{#1}
\hypersetup{pdftitle={What Makes a Good Harness for Robot-Use Agents?},
  pdfauthor={Hengyi Liu, Jiawei Gu, Linjie Li, Benlin Liu, Kangrui Wang, Yiming Liu, Xiang Fan, Manling Li, Ranjay Krishna}}
\colorlet{revisionblue}{black}
\colorlet{checkclaim}{black}
\begin{document}
\thispagestyle{empty}
\pdfbookmark[1]{Overview}{title}
\begingroup
\setlength{\parindent}{0pt}
\setlength{\parskip}{0pt}
\captionsetup{hypcap=false,justification=justified}
{\centering
\fontsize{23}{26}\selectfont\bfseries What Makes a Good Harness\\for Robot-Use Agents?\par}
\vspace{9pt}
{\centering\rmfamily
{\fontsize{10.5}{13.3}\selectfont Hengyi Liu$^{1*}$, Jiawei Gu$^{1*}$, Linjie Li$^{1*}$, Benlin Liu$^{1*}$, Kangrui Wang$^{2*}$,\\
Yiming Liu$^3$, Xiang Fan$^1$, Manling Li$^{2\dagger}$, Ranjay Krishna$^{1\dagger}$\par}
\vspace{5pt}
{\fontsize{9.35}{11.6}\selectfont$^1$University of Washington\quad $^2$Northwestern University\quad $^3$Tsinghua University\par}
\vspace{2pt}
{\fontsize{8.65}{10.6}\selectfont$^*$Equal contribution\qquad $^\dagger$Equal advising\par}}
\begin{tcolorbox}[enhanced,colback=spabg,frame hidden,boxrule=0pt,arc=2.5mm,
  left=12pt,right=12pt,top=9pt,bottom=10pt,boxsep=0pt,before skip=20pt,after skip=20pt]
{\centering\bfseries\fontsize{12}{14}\selectfont Abstract\par}
\fontsize{10.6}{13.25}\selectfont
\reportprose
\setlength{\parskip}{4pt}
\noindent
When a model writes code to control a robot, which decisions should the program make on its own?
We argue that the program should handle corrections that cannot wait for the model's next reply.
For actions that would be hard to undo, the model should use the program to check its plan before the robot moves.

We build \textbf{Robo-Pi}, a simple, extensible \emph{harness} that runs the model's code in a persistent Python workspace.
Its core can schedule a controller to read sensors and adjust commands while the model reasons.
Before issuing a motion command, the program can use saved depth maps and camera calibration to check a planned path for collisions.
Skills written in plain text can guide the choice of checks, and the program can call learned control policies as tools.

With GPT-6.1 Sol at high reasoning effort, Robo-Pi closely matched Codex's success rate across all 481 Embodied First Exam (EFE) Standard core tasks.
It used 48.8\% fewer input tokens per trial.
Robo-Pi's simple, modular design provides a common baseline for studying what makes a good harness for robot use.
The harness should let the program correct actions between model calls and supply tools the model struggles to replace with its own code.

\setlength{\parskip}{0pt}
\vspace{3mm}
\newcommand{\roboPiProject}{https://henryliu0405.github.io/robo-pi/}
\definecolor{projectblue}{HTML}{429DBF}
\newcommand{\roboPiGlobe}{%
  \tikz[baseline=-3.1375pt,x=4.762pt,y=4.762pt,line width=.64pt,projectblue]{%
    \draw[fill=projectblue!10!white] (0,0) circle[radius=1];
    \draw (0,0) ellipse[x radius=.5,y radius=1]
          (0,-1) -- (0,1) (-1,0) -- (1,0)
          (150:1) -- (30:1) (210:1) -- (330:1);
  }}
\noindent\href{\roboPiProject}{%
  \textcolor{black}{\roboPiGlobe%
    \hspace{4pt}{\normalfont\sffamily\bfseries\fontsize{8.5}{11}\selectfont Project Page:}}%
  \hspace{4pt}{\color{accentink}\normalfont\ttfamily\fontsize{9}{11}\selectfont\roboPiProject}}\par
\end{tcolorbox}

\noindent\includegraphics[width=\linewidth]{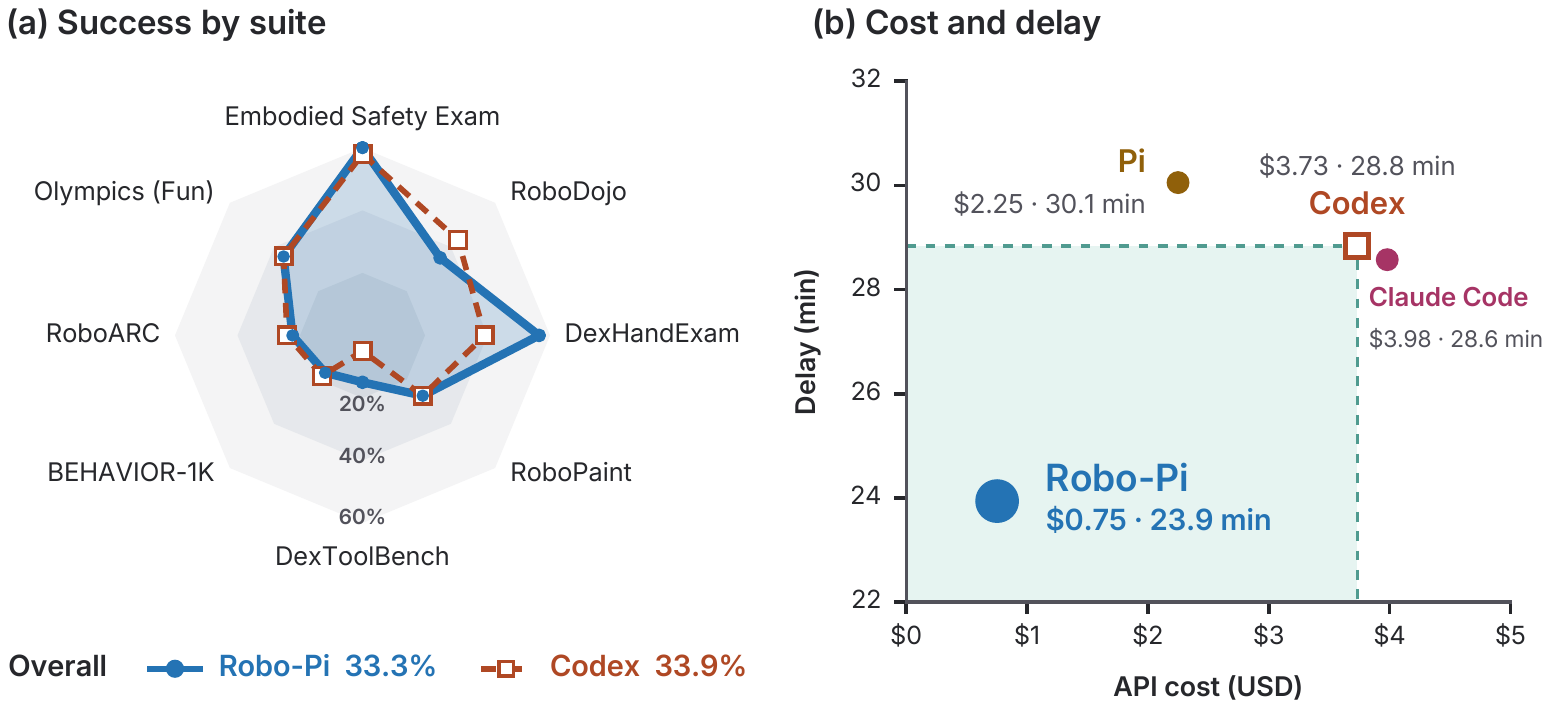}\par
\captionof{figure}{GPT-6.1 Sol achieved similar success rates in Robo-Pi and Codex at high reasoning effort.
\textbf{(a)}~Overall rates cover 481 EFE Standard core tasks. The radar chart includes suites with at least 20 matched tasks.
\textbf{(b)}~At medium effort, Sol solved 26 of 79 tasks in Robo-Pi and 26 in Codex, with 17 in common. Of the four harnesses, only Robo-Pi had both lower mean API cost and shorter mean delay than Codex (green region).}\label{fig:overview}
\endgroup

\Needspace{10\baselineskip} %
\section{Introduction}
\label{sec:introduction}
\noindent
\revision{Robot-use agents must operate in a physical world that continues to change while the model reasons.
By the time a model tells a robot to tighten its grasp, the object may already be on the floor.}
\revision{Vision-language models can now plan robot actions~\citep{driess2023palme} and write programs that respond to sensor feedback~\citep{liang2022code,mu2024robocodex}.
A model could, for example, program the robot in advance to react at the first sign of a slip.
The \emph{coding harness} that executes this program~\citep{wang2024executable} must then allow it to observe and control the robot between model calls.}

\begin{tcolorbox}[colback=spabg,frame hidden,boxrule=0pt,arc=2mm,left=9pt,right=9pt,top=7pt,bottom=7pt,boxsep=2pt,
left skip=7pt,right skip=7pt,before skip=8pt,after skip=7pt]
\bfseries How should a model and its harness divide the work of controlling a robot?
\end{tcolorbox}

\revision{We propose \textbf{dividing the work according to how quickly the robot must respond and how hard an action is to reverse} (Sec.~\ref{sec:harness-analysis}).
We built \textbf{Robo-Pi} (Sec.~\ref{sec:method}) by extending the Pi coding harness~\citep{anonymousXXXXpi} with a Python workspace that preserves code and observations across model calls.
When a correction cannot wait, Robo-Pi's core can run a controller while the model reasons.
When a motion would be costly to reverse, the program can check the path before the robot moves.
In one trial, for example, the program predicted that a corner of a laptop would hit a nearby box, so the model changed the lift direction.
Researchers can extend this simple baseline by adding skills or registering learned policies as tools.}

\revision{With GPT-6.1 Sol, Robo-Pi closely matched Codex's success rate across the full Standard core set of the Embodied First Exam (EFE)~\citep{wang2026embodied-2}.
At high reasoning effort, Sol solved 33.3\% of the 481 tasks in Robo-Pi and 33.9\% in Codex (Figure~\panelref{fig:overview}{a}).
In a separate comparison at medium effort, Sol solved 26 of 79 tasks in each harness.
The estimated API cost averaged \$0.75 per trial in Robo-Pi, about one-fifth of the \$3.73 in Codex (Figure~\panelref{fig:overview}{b}).}

\revision{Robo-Pi lets us study how the model and the harness each shape robot behavior.
We compare eight models on 180 EFE tasks in Robo-Pi (Sec.~\ref{sec:full-suite}).
With the model and task fixed, we ask when changing the harness saves time or money and how it affects what agents do between calls.
We also test which tools a model can replace with its own code and whether more reasoning improves robot control.}

\begin{tcolorbox}[
  enhanced, frame hidden, boxrule=0pt, colback=findingbg,
  borderline west={2pt}{0pt}{take}, sharp corners,
  boxsep=0pt, left=10pt, right=10pt, top=7pt, bottom=5pt,
  before skip=7pt, after skip=6pt
]
{\sffamily\bfseries\color{black}Key findings\par}
\fontsize{10.5}{13.1}\selectfont
\begin{enumerate}[label=\textbf{\arabic*.}, leftmargin=1.5em, topsep=3pt, itemsep=6pt, parsep=0pt, partopsep=0pt]
\item \textbf{Robo-Pi used fewer input tokens on most tasks. Most time savings came from a few failures (Sec.~\ref{sec:coreset}).}
\revision{At high effort, Sol used fewer input tokens in Robo-Pi than in Codex on 396 of the 481 tasks in the expanded core set.
On the 79 tasks at medium effort, Sol's trials were 17.0\% shorter on average in Robo-Pi,} \textcolor{checkclaim}{largely because failed HumanoidBench trials ended earlier.}
\revision{Gemini~4~Argon used fewer input tokens in Robo-Pi but cost more per trial on average.}

\item \textbf{A robot harness can support more physical interactions with fewer model calls (Sec.~\ref{sec:harness-comparison}).}
\revision{GPT-6.3 Astra solved 35 RoboDojo tasks in Robo-Pi and two Codex settings.
On those tasks, it sent more action sequences in Robo-Pi than in native Codex.
It made fewer calls before acting and more afterward.
Across all 180 tasks, it averaged slightly more calls in Robo-Pi.}

\item \textbf{The value of a robot tool depends on how well the model can replace it (Sec.~\ref{sec:abl-tools-observations}).}
\revision{When we removed the tools for locating objects in 3D, Gemini and Sol both wrote their own code.
Gemini solved 12 fewer RoboDojo tasks and Sol solved four fewer.}

\item \textbf{\revision{Solving more tasks at higher reasoning effort does not by itself demonstrate better robot control} (Sec.~\ref{sec:abl-budget}).}
\revision{Sol and Gemini solved more tasks at higher effort.
Sol made fewer large motion errors even on tasks it still failed.}
\textcolor{checkclaim}{Fewer Gemini trials ended in a request failure.}
\end{enumerate}
\end{tcolorbox}

A good harness lets programs act on feedback between model calls.
Which tools it should provide depends on how reliably and efficiently the model can replace them.

\section{From Coding Harnesses to Robot Harnesses}
\label{sec:harness-analysis}

\begingroup
\setlength{\parskip}{2pt plus 1pt minus 1pt}
\titlespacing*{\subsection}{0pt}{8pt}{4pt}
\setlength{\intextsep}{4pt}
\newcommand{\harnessKey}[1]{\textbf{#1}}

\noindent
\revision{What changes when a coding agent controls a robot?
We use a simple example from a recorded trial to illustrate four demands that physical interaction places on a coding harness.
In this trial, the agent had to carry a simulated jar to a target with the lid closed.}

\subsection{What does robot interaction demand of a harness?}
\label{sec:action-feedback}

\revision{The agent tested its grasp with a short lift (Fig.~\ref{fig:jar-lift-test}).
Once the command finished, could the robot carry the jar, or should it try another grasp?}

\begingroup
\setlength{\intextsep}{5pt}
\begin{figure}[H]
  \centering
  \includegraphics[width=\linewidth]{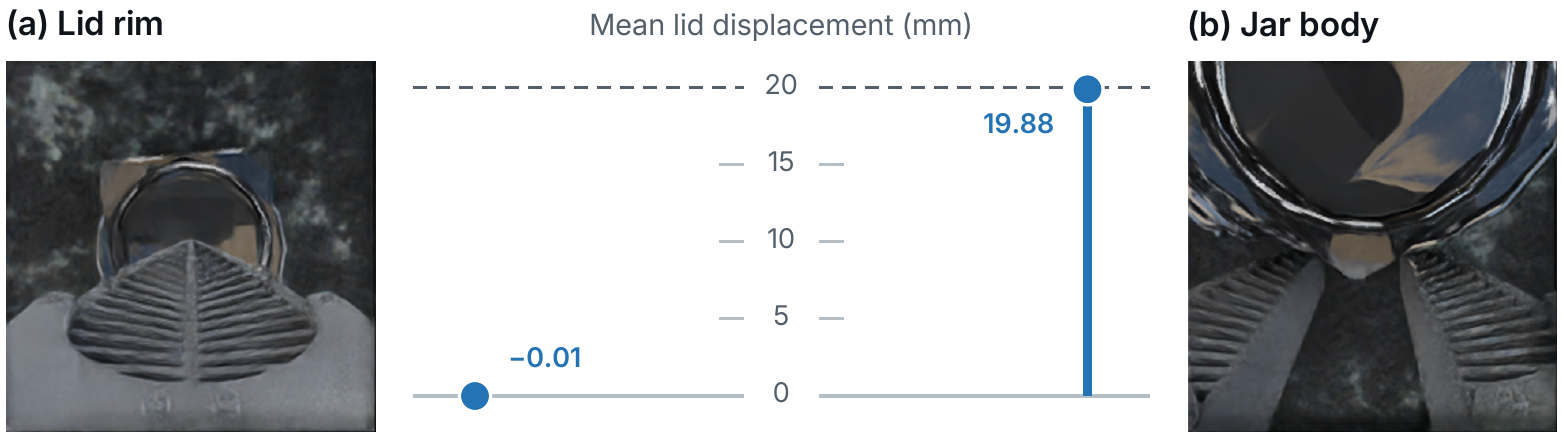}
  \caption{\revision{\textbf{Both 20\,mm lift commands completed, but only one lifted the jar.} In one Robo-Pi trial, the program measured the mean height change at three points on the lid for the first (a) and fourth (b) lifts.}}
  \label{fig:jar-lift-test}
\end{figure}
\endgroup

\noindent
\harnessKey{Task completion requires physical verification}~\citep{wang2026towards}.
Both lift commands completed.
The lid barely moved on the first lift, so the model tried another grasp.
On the fourth, the lid rose with the gripper and the robot carried the jar to the target.

\noindent
\harnessKey{Routine interface work consumes the task budget.}
Each new grasp required another check.
Sending each pair of camera views to the model would use more input tokens.
The program compared saved views~\citep{wang2026embodied} and returned just the change in lid height.

\noindent
\harnessKey{The environment has its own clock.}
The simulator paused after each lift.
If it had kept running, a slipping jar could have fallen before the model replied.

\noindent
\harnessKey{Actions can be costly to reverse.}
A program can check and revise a planned lift before the robot moves~\citep{zhou2024codeasmonitor}.
A dropped jar may land out of reach.

\subsection{What belongs in the harness, and what should stay with the model?}
\label{sec:design-framework}

The harness can save views to reduce the cost of repeated checks.
\reportAccent{Timescale} determines who responds (Tab.~\ref{tab:design-responsibilities}).
The \harnessKey{model} can plan a new grasp during a pause.
Its \harnessKey{program} can respond to a slip immediately by applying a rule the model wrote in advance.

\revision{\reportAccent{Reversibility} guides what the harness should supervise.
We treat the harness as an \emph{operating system} whose \harnessKey{core} runs the program and controls access to the robot.
For example, stopping after a successful lift would have ended the trial before delivery.
We propose that the core check for evidence of task completion before accepting a stop request.}

\begin{table}[H]
\centering
\small
\caption{\revision{We propose dividing control according to timescale and reversibility.}}
\label{tab:design-responsibilities}
\begin{tabularx}{\linewidth}{@{}>{\raggedright\arraybackslash}p{.155\linewidth} >{\raggedright\arraybackslash}X >{\raggedright\arraybackslash}X@{}}
\toprule
\tblhead{Timescale} & \tblhead{Reversible} & \tblhead{Costly to reverse}\\
\midrule
\textbf{Fast}\newline Within a control loop &
\tblfocus{Core} saves observations.\newline \revision{The program can reuse views that the core left out of a model call.} &
\tblfocus{Core} grants exclusive control.\newline \revision{One program at a time can adjust the grasp as feedback arrives.}\\
\addlinespace[4pt]
\textbf{Slow}\newline Can wait for the model &
\tblfocus{Model} plans the grasp.\newline \revision{It chooses where to grip the jar and how to test the grasp.} &
\tblfocus{Core} manages the trial.\newline \revision{It tracks deadlines and budgets, checks stop requests, and handles interruptions.}\\
\bottomrule
\end{tabularx}
\end{table}

\revision{The harness should make the same feedback available at both timescales.
The program can use it to correct a motion in progress, and the model can use it later to revise its plan.}
\endgroup

\section{Robo-Pi}
\label{sec:method}
\begingroup
\titlespacing*{\subsection}{0pt}{9pt plus 1pt minus 1pt}{4pt}
\setlength{\parskip}{2.4pt plus 1pt minus 1pt}
\setlength{\intextsep}{7pt}
\newcommand{\methodKey}[1]{\textbf{#1}}

\noindent
\revision{Robo-Pi lets the \reportAccent{model} delegate control to a Python \reportAccent{program}.
We extend the Pi coding harness~\citep{anonymousXXXXpi} with a persistent Python read-eval-print loop (REPL).
The \reportAccent{core} runs the program, preserves its state, and manages access to the robot.
The program calls \emph{tools} to read sensors, perform calculations, and issue commands.
\emph{Skills} are instructions that help the model decide what to check and how to respond.}

\revision{We use two feedback loops on different timescales (Figure~\panelref{fig:architecture}{a}, Section~\ref{sec:design-framework}).
In the outer loop, the model calls \texttt{python(code)} to run a block of code (a \emph{cell}) and receives text and selected images.
In the inner loop, the program can adjust commands several times per cell using robot feedback.}

\begin{figure}[H]
\centering
\includegraphics[width=\linewidth]{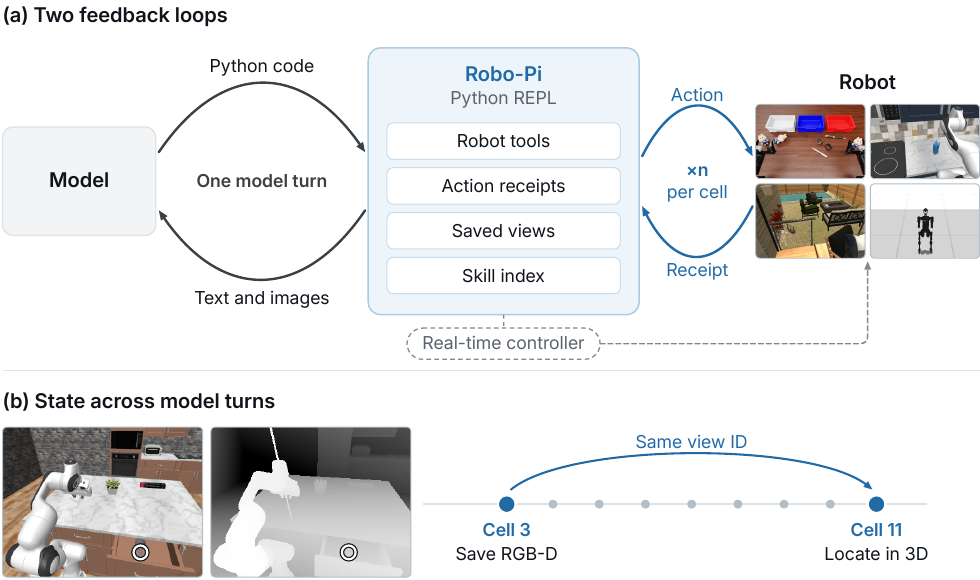}
\caption{\revision{Robo-Pi lets a program correct a motion within a model turn and reuse observations across turns.
\textbf{(a)}~An action receipt reports a command's status and any robot feedback. An optional controller can act while the model reasons.
\textbf{(b)}~In Cell~3, \texttt{observe\_rgbd} captures a color image and depth map (RGB-D) under one view ID.
In Cell~11, the program passes this ID and the circled pixel $(220,200)$ to \mbox{\texttt{pixel\_to\_world}}, which returns the world coordinates $(3.38,-2.85,0.78)$\,m.}}
\label{fig:architecture}
\end{figure}

\subsection{The program acts on feedback between model calls}
\label{sec:closed-loop-execution}

\revision{To correct a motion, the program needs to know how far the robot moved.
We pair each motion command with an \emph{action receipt}.
The core records the request ID, execution status, and any feedback or observations the robot returns.
For asynchronous commands, the first receipt may confirm only that a command was scheduled.
The program can then poll the robot's state to track execution.}

\revision{For example, if the gripper stops short, the program can compare its measured position with the target.
It can call \mbox{\texttt{submit\_actions}}, one of six core tools, to send a revised sequence of control steps in the same cell.
Even if the gripper reaches its target, the object may stay in place.
In the jar trial (Section~\ref{sec:action-feedback}), the program checked the lid's height to see whether it rose with the gripper.}

\revision{In a dynamic environment, a robot may need to act after a cell returns and before the next model reply (e.g., to tighten its grasp on a slipping object).
\methodKey{We designed the core to schedule a Python controller that runs while the model reasons.}
The controller follows a rule the model wrote in advance.
The robot interface must let it read sensors and issue commands between turns.
The core grants it exclusive access to the motion interface until it finishes or is stopped (Table~\ref{tab:design-responsibilities}).}

\Needspace{8\baselineskip}
\subsection{The core preserves code and observations across model calls}
\label{sec:harness-architecture}

\revision{Some checks span several model calls.
For example, one cell can record an object's position before a motion and a later cell can measure its displacement.
We run all cells for a task in one Python REPL so the program can reuse the code and the earlier measurement.
The core manages this workspace much as an operating system manages a process, preserving variables and functions across cells (Table~\ref{tab:os-mapping}).}

\revision{The camera pose can change while the model selects a pixel.
A wrist camera, for instance, moves with the arm.
We therefore save the color image, depth map, and camera calibration together under one view ID.
The program can send the model just the color image.
A later cell can pass the pixel coordinates and view ID to \mbox{\texttt{pixel\_to\_world}} (Figure~\panelref{fig:architecture}{b}).
The tool uses the depth and calibration at capture time to recover the point's original 3D position.}

\revision{To save input tokens (Section~\ref{sec:action-feedback}), we limit how many images each model request includes.
\methodKey{The program can still use saved views that fall outside this image window.}
It can display a view again or return just a measurement.
In the jar trial, the program used saved views to measure lid height at three fixed pixels before and after each lift.
The model could compare the height changes with the commanded 20\,mm lift without requesting the images again.
Figure~\ref{fig:jar-lift-test} reports the mean across the three pixels.}

\resultcaption{table}{\revision{Like an operating system (OS), Robo-Pi manages state and access to the robot.}}
\begingroup
\colorlet{spatheme}{black}%
\begingroup
\setlength{\intextsep}{8pt}
\begin{table}[H]
\centering
\small
\efeTable{}{\captionsetup{width=0.95\linewidth,skip=5pt}}
\caption{The model writes the program, and Robo-Pi manages its execution, state, and access to the robot.}
\label{tab:os-mapping}
\efeTable{}{\renewcommand{\arraystretch}{1.02}}
\begin{tabularx}{\efeTable{\linewidth}{0.88\linewidth}}{@{}>{\bfseries\leavevmode\color{spatheme}}p{\efeTable{.26}{.23}\linewidth}>{\raggedright\arraybackslash}X@{}}
\toprule
\textbf{OS abstraction} & \leavevmode\color{spatheme}\textbf{Counterpart in Robo-Pi} \\
\midrule
User program & Python cells written by the model \\
Process & Persistent Python REPL with shared state across cells \\
Scheduling & Optional realtime controller operating between model turns \\
\addlinespace[2pt]
System call & \tblfocus{Six core operations} for sensing and control \\
Device driver & Robot-specific command interface \\
System service & \tblfocus{16 optional tools} for geometry, motion, kinematics, and view recall \\
System log & Action receipts and saved observations with IDs \\
\addlinespace[2pt]
Software package & \tblfocus{35 general skills} loaded on demand \\
Loadable driver & Learned policies registered as optional tools \\
\bottomrule
\end{tabularx}
\end{table}
\endgroup

\endgroup

\subsection{The model decides what to verify and how to respond}
\label{sec:general-skills}

\revision{We let the model choose what to verify because each decision can require different evidence.
In the jar trial, for example, the model used the change in lid height to decide whether to carry the jar.
To verify delivery, it would also need to check that the jar reached the target with its lid closed.}

\paragraph{Choosing a check.}
\phantomsection\label{sec:robot-tools}%
\revision{The tools available for a given check depend on the robot.
\methodKey{We separate the check a skill recommends from the code that performs it.}
Robo-Pi indexes 35 built-in skills in eight groups and loads their instructions on demand.
When skills are enabled, the model must select and read one before its first robot action.
We use each robot's specification to determine which optional tools the program can call (Table~\ref{tab:robot-tools}).\footnote{Developers can add a skill by supplying a directory with a \texttt{SKILL.md} file that names the skill and describes when and how to use it.
They can register local models or external services as tools. Examples include world models, navigation models, vision-language-action policies, and policies trained by reinforcement learning.}}

\revision{The \texttt{verify-the-lift} skill, for example, recommends comparing how far the object and the gripper rise.
The program can call \mbox{\texttt{pixel\_to\_world}} to measure the height of a visible point on the object before and after a short lift.
Without this \emph{spatial helper}, the model can write code to compute the same height from depth and camera calibration.}

\revision{When a correction cannot wait, the model can delegate both the check and the response (Section~\ref{sec:design-framework}).
For example, it can write a controller that monitors the grasp during the lift and tightens it at the first sign of a slip.
If the object stays on the table, the program can return the measured displacement so the model can plan a new grasp.}

\resultcaption{table}{\revision{Robo-Pi provides six core operations on every robot and up to 16 optional operations.
SAM3 is an optional segmentation model. IK and FK stand for inverse and forward kinematics.
The spatial group also enables the REPL helper \texttt{relate}, and the action group enables \texttt{submit\_named}.}}
\begin{table}[H]
\centering
\small
\caption{Robot operations in Robo-Pi. The core set is always available, and the four optional groups are removed in the ablations of Section~\ref{sec:ablations}. A robot exposes only the operations its specification supports. Removing the spatial or action group also removes the REPL helper \texttt{relate} or \texttt{submit\_named}, respectively.}
\label{tab:robot-tools}
\newcommand{\toolpair}[2]{%
  \efeTable{\makebox[.45\linewidth][l]{\texttt{#1}}}{\texttt{#1}, }\texttt{#2}}
\newcommand{\toolsep}{\efeTable{\newline}{, }}
\efeTable{\setlength{\tabcolsep}{4pt}}{}
\newcommand{\toolmargin}{\efeTable{\hspace{\tabcolsep}}{}}
\begin{tabularx}{\linewidth}{@{\toolmargin}l>{\raggedright\arraybackslash}X>{\raggedright\arraybackslash}p{\efeTable{5.5cm}{5cm}}@{\toolmargin}}
\toprule
\tblhead{Group} & \tblhead{Operations} & \tblhead{Availability} \\
\midrule
\efeTable{\rowcolor{spabg}}{}
\tblfocus{Core (6)} & \toolpair{robot\_spec}{observe\_rgbd}\toolsep
  \toolpair{read\_proprioception}{save\_observation}\toolsep
  \toolpair{submit\_actions}{watch} & \tblfocus{All robots} \\
\addlinespace
\tblhead{Spatial (7)} & \toolpair{pixel\_to\_world}{depth\_to\_pointcloud}\toolsep
  \toolpair{stereo\_triangulate}{transform\_pose}\toolsep
  \toolpair{fit\_geometry}{ground\_object}\toolsep
  \texttt{ground\_feature} & Triangulation needs a calibrated camera pair; grounding uses SAM3 masks when enabled \\
\addlinespace
\tblhead{Action (6)} & \toolpair{move\_end\_effector}{execute\_joint\_trajectory}\toolsep
  \toolpair{generate\_pose\_path}{gripper\_control}\toolsep
  \toolpair{preview\_action}{return\_to\_pose} & End-effector motion needs end-effector pose actions; trajectories and gripper control need joint-position actions \\
\addlinespace
\tblhead{Kinematics (2)} & \toolpair{solve\_ik}{forward\_kinematics} & Robots whose simulator exposes IK and FK \\
\addlinespace
\tblhead{Ego recall (1)} & \texttt{recall\_ego} & Robots with first-person body feedback \\
\bottomrule
\end{tabularx}
\end{table}

\paragraph{Planning and verifying a motion.}
\revision{For a new grasp, the program plans a motion from the gripper's current pose to a target pose.
It can compute the current pose from measured joint positions using forward kinematics.
To locate the object, the model selects pixels on its surface or requests a SAM3 mask when available.
The program recovers 3D points from depth and camera calibration or triangulates matching pixels in a calibrated stereo pair.
From these points, it computes the target pose.
Some robots accept the pose directly.
For joint control, our optional inverse kinematics tool converts the pose to joint targets.
The program formats them in the required order and units.}

\revision{Even when the target pose is reachable, the gripper or the object it holds may hit an obstacle along the way.
For motions that are costly to reverse, the program can check the path before issuing a command (Section~\ref{sec:design-framework}).
In the laptop trial (Section~\ref{sec:introduction}), the program predicted that a corner of the laptop would hit a box.
The model revised the lift direction before the robot moved.}

\revision{Verifying task completion requires a different check.
After release, the program used a fresh observation to verify that the laptop stood upright in the rack.
In Robo-Pi, the model decides when to stop and can end the task before making that observation.
We therefore propose that the core check for evidence of task completion before accepting a stop request (Table~\ref{tab:design-responsibilities}).}

\endgroup

\resultheadingstyle
\section{What Shapes the Performance of Robot-Use Agents?}
\label{sec:results}

Robo-Pi lets a program correct a motion without waiting for another model reply (Section~\ref{sec:method}).
We therefore track model calls and robot interactions separately.
We first compare eight models in Robo-Pi (Section~\ref{sec:full-suite}).
To compare harnesses, we hold the model and task fixed.
We study cost and elapsed time with Sol (Section~\ref{sec:coreset}) and robot interaction with Astra (Section~\ref{sec:harness-comparison}).
Finally, we vary Robo-Pi's tools and skills (Section~\ref{sec:abl-tools-observations}) and the reasoning effort per reply (Section~\ref{sec:abl-budget}).

\setupedit{Our main evaluation covers 180 Embodied First Exam (EFE) tasks~\citep{wang2026embodied-2}.
The suite includes 54 tasks from RoboDojo~\citep{chen2026robodojo}, 51 from RoboCasa365~\citep{nasiriany2026robocasa365}, 55 from \mbox{HumanCLAW}~\citep{siyao2026humanclaw}, and 20 from \mbox{HumanoidBench}~\citep{sferrazza2024humanoidbench}.
On the 169 Standard tasks, the simulator advances only when the agent calls it.
On the 11 Realtime tasks, it keeps running while the model reasons.
The EFE verifier scores each trial, and trials that reach the one-hour limit count as failures.}

\setupedit{We count each request for a reply as one \emph{model call} and record provider retries separately.
Response latency measures the wait for a reply.
\emph{Delay} covers the whole trial, including code execution.
A short trial can reflect quick success or an early stop.
We report task success alongside mean delay and estimated API cost, including failures in both averages.}

\Needspace{9\baselineskip}
\subsection{How do models differ in the same harness?}
\label{sec:full-suite}
\label{sec:performance}

\revision{In Robo-Pi, models with similar call counts differed in both task success and elapsed time.
Of the eight models we tested, GPT-6.3 Astra (hereafter Astra) solved the most tasks and had the shortest mean trial time (Table~\ref{tab:full-suite}).
Astra averaged 65.3 calls per trial, compared with 62.5 for Gemini 4 Argon and 62.4 for Claude Opus 5.5.}

\setupedit{On each task, all eight models had access to the same tools and skills.
We used Pi's default system prompt and a persistent Python workspace, with no learned control policies.
We disabled SAM3 to test the models without external segmentation.
We evaluated SAM3 separately with Sol and Gemini (Appendix~\ref{app:ablation-details}).
\emph{Reasoning effort} controls how much computation we request per reply.
We estimate API cost from request logs and provider rates (Appendix~\ref{app:pricing}).}

\begingroup
\setlength{\intextsep}{7pt}
\captionsetup{skip=5pt}
\resultcaption{table}{GPT-6.3 Astra led all four benchmarks and solved 68.3\% of the 180 tasks in Robo-Pi.
We used high reasoning effort for Qwen and medium effort for the other models.
Trial averages include failures. The mean API cost for Claude Opus 5.5 covers the 179 trials with complete logs.}
\begin{table}[H]
\centering
\small
\caption{Robo-Pi on 169 Standard and 11 Realtime tasks. Qwen ran at high effort and the other models at medium effort.}
\label{tab:full-suite}
\label{tab:gemini-main}
\setlength{\tabcolsep}{\efeTable{2.15pt}{2.5pt}}
\begin{tabular*}{\linewidth}{@{\extracolsep{\fill}}l*{4}{N}F{N}NF{N}N@{}}
\toprule
 & \multicolumn{5}{c}{\tblhead{Success rate (\%)}} & \multicolumn{3}{c}{\tblhead{Mean per trial}} \\
\cmidrule(lr){2-6}\cmidrule(l){7-9}
\tblhead{Model} & \tblhead{RoboDojo} & \tblhead{RoboCasa365} & \tblhead{HumanCLAW} & \tblhead{HumanoidBench} & \tblhead{Overall} &
  \efeTable{\tblhead{Req.} & \tblhead{Delay (min)} & \tblhead{USD}}{\trialmetrics} \\
\midrule
\tblfocus{GPT-6.3 Astra} & 88.9 & 90.2 & 40.0 & 35.0 & \tblfocus{68.3} & 65.3 & \tblfocus{13.2} & 2.46 \\
GPT-6 Astra & 29.6 & 66.7 & 32.7 & 15.0 & 39.4 & 54.1 & 19.1 & 3.41 \\
GPT-6.1 Sol & 27.8 & 62.7 & 34.5 & 15.0 & 38.3 & 52.9 & 19.7 & 0.51 \\
GPT-6.1 Terra & 31.5 & 47.1 & 36.4 & 10.0 & 35.0 & 71.9 & 20.5 & 0.35 \\
Claude Opus 5.5 & 25.9 & 56.9 & 12.7 & 10.0 & 28.9 & 62.4 & 24.4 & 1.89 \\
Claude Sonnet 5.5 & 1.9 & 23.5 & 1.8 & 10.0 & 8.9 & 54.1 & 17.2 & 0.70 \\
Gemini 4 Argon & 55.6 & 51.0 & 34.5 & 10.0 & 42.8 & 62.5 & 32.8 & 4.33 \\
\midrule
Qwen4-35B-A3B & 3.7 & 11.8 & 7.3 & 10.0 & 7.8 & 114.5 & 23.4 & 0.11 \\
\bottomrule
\end{tabular*}
\end{table}

\revision{\textbf{An agent can make fewer model calls and still spend more time waiting for replies.}
Including retries, Robo-Pi waited an average of 25.5 seconds per call for Gemini and 7.0 seconds for Astra.
Gemini's trials took 19.6 minutes longer on average, and the extra wait accounted for about 19 minutes of that gap (Appendix~\ref{app:full-suite-details}).}

\revision{On Realtime tasks, the robot may need to act during that wait (Section~\ref{sec:closed-loop-execution}).
We compare Standard and Realtime runs on the same HumanoidBench tasks (Appendix~\ref{app:analysis-time}).
Appendix~\ref{app:repl-usage} describes how Gemini used Robo-Pi's built-in controller and its own trajectory scripts.}

\revision{\textbf{Call counts and trial times can hide how models use feedback to catch errors.}
Gemini and Opus averaged nearly identical call counts, yet Gemini solved 42.8\% of the tasks and Opus solved 28.9\%.
Checking alignment before release can spare the robot a second grasp (Section~\ref{sec:design-framework}).
On the RoboDojo stacking toy, Gemini's program used a wrist image to measure the offset between the second star's hole and the peg (Figure~\ref{fig:case-stacking-toy}).
Gemini revised the target before lowering the star and went on to place all ten pieces.
Opus ended the trial with several stars beside the peg.}

\begin{figure}[H]
  \centering
  \includegraphics[page=1,width=\linewidth]{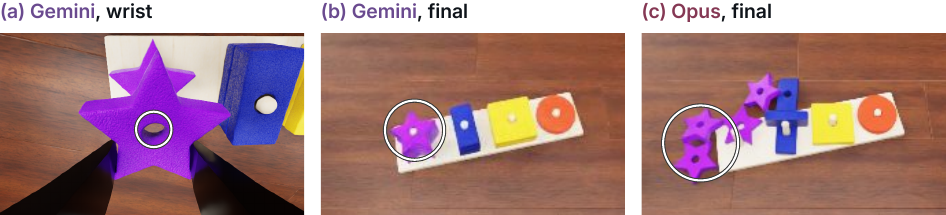}
  \caption{Gemini checked the alignment of a star before lowering it onto the leftmost peg.
  \textbf{(a)}~Its program measured a 2.3\,mm offset between the second star's hole and the peg.
  \textbf{(b, c)}~The final views show all four stars on the peg for Gemini and several beside it for Opus.}
  \label{fig:case-stacking-toy}
\end{figure}

\endgroup

\Needspace{9\baselineskip}
\subsection{When do fewer input tokens save time or money?}
\label{sec:coreset}

\revision{A program can save input tokens by returning a measurement in place of an image (Section~\ref{sec:harness-architecture}).
Over a trial, the total also depends on how often the harness calls the model.
We paired GPT-6.1 Sol's trials in Robo-Pi with its public Codex trials across 32 EFE suites.
For tokens and cost, we used high effort on the Standard core set, which grew from 456 to 481 tasks.
Time limits matched across harnesses and ranged from 30 minutes to four hours.
For elapsed time, we used medium effort and a one-hour limit on 79 tasks from the 180-task suite.
These included 19 RoboDojo tasks and 20 from each other benchmark.}

\begin{findings}{1}{Input tokens and elapsed time}
  {Robo-Pi used fewer input tokens on most tasks.
Most time savings came from a few failures.}
\item At high effort, Sol used fewer input tokens in Robo-Pi than in Codex on \textbf{396 of 481 tasks}.
\item On 79 tasks at medium effort, Robo-Pi reduced Sol's mean elapsed time by 17.0\% relative to Codex.
Fifteen failed HumanoidBench trials accounted for \textbf{91.2\%} of the time saved.
\end{findings}

Sol used 48.8\% fewer input tokens per trial in Robo-Pi while solving 160 of the 481 core tasks, compared with 163 in Codex.\footnote{The Codex results come from EFE's public \href{https://huggingface.co/datasets/MLL-Lab/embodied-exam-data/tree/82b1b3bd74b112876736396f39a684d98979ce93/leaderboard}{leaderboard trials} and \href{https://huggingface.co/datasets/MLL-Lab/embodied-exam-runs/tree/9ce945d1691c74da222ccf7abe25c88808823273}{run records}.}
At the same API rates, estimated cost was 35.1\% lower in Robo-Pi on the 480 tasks with complete logs in both harnesses.
To see where the token savings arose, we paired model calls in order on each of these 480 tasks until one run ended.
The unpaired calls used 5.14 billion input tokens in Codex and 0.75 billion in Robo-Pi, accounting for 90.4\% of the net input token savings (Appendix~\ref{app:core-details}).

\begin{figure}[H]
  \centering
  \includegraphics[width=\linewidth]{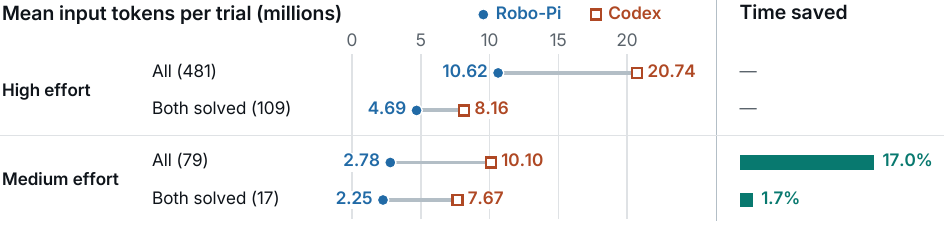}
  \caption{Sol used fewer input tokens in Robo-Pi than in Codex at both effort levels. At medium effort, mean trial time was 17.0\% shorter overall but only 1.7\% shorter on the 17 tasks Sol solved in both.}
  \label{fig:sol-comparison}
\end{figure}

A failed run can use fewer tokens simply by stopping early, so we also compared successful runs.
On the 109 core tasks Sol solved in both harnesses (\emph{shared successes}), it used 42.5\% fewer input tokens in Robo-Pi (Figure~\ref{fig:sol-comparison}).
On the ManiGuard jar task at high effort (instance~13, Figure~\ref{fig:jar-lift-test}), both runs delivered the jar with its lid closed.
In Codex, Sol inspected images and the gripper opening to check its grasp.
In Robo-Pi, its program compared saved views and returned just the change in lid height.
The full trials used 6.59 million input tokens in Codex and 1.70 million in Robo-Pi.
We cannot isolate the savings from reusing views.

\textbf{At medium effort, Sol saved little time on tasks it solved in both harnesses.}
It used fewer input tokens in Robo-Pi on all 79 tasks and solved 26 in each harness (Figure~\panelref{fig:overview}{b}).
On the 17 shared successes, Sol used 70.6\% fewer input tokens in Robo-Pi but finished just 1.7\% sooner on average.

\paragraph{Other models and harnesses.}
Token savings did not always lower API costs.
At medium effort on the 79 tasks, Sol, Gemini, and Opus each used fewer input tokens on average in Robo-Pi than in Codex, Claude Code, or Pi.
This held in all nine comparisons even on shared successes.
Opus had complete token logs on 78 tasks (Appendix~\ref{app:model-harness}).
Relative to Codex, Gemini solved two more tasks in Robo-Pi and Opus solved nine fewer.

Gemini used about half as many input tokens in Robo-Pi as in Codex, yet its estimated cost per trial was higher (\$5.76 versus \$3.82, Table~\ref{tab:harness-medium}).
The harnesses routed requests differently. Discounted cached tokens accounted for 43.0\% of Gemini's input in Robo-Pi and 86.7\% in Codex.

\subsection{How does the harness change robot interaction?}
\label{sec:harness-comparison}

One model reply can lead to several \emph{action submissions}, each sending a sequence of control steps.
We also counted separate \emph{observation requests} for fresh sensor data.
This count excludes feedback returned with an action (Section~\ref{sec:closed-loop-execution}) and views the program reads from memory (Section~\ref{sec:harness-architecture}).

We ran Astra, which led all four benchmarks, at medium effort on all 180 tasks in Robo-Pi and two Codex configurations.
One used the default image policy (native Codex).
In the other, we limited Codex to 20 images per request, matching Robo-Pi's limit for Astra.

\begin{findings}{2}{Robot interaction}
  {A robot harness can support more physical interactions with fewer model calls.}
\item Astra solved 35 RoboDojo tasks in all three settings.
On those tasks, it made \textbf{7.4\% fewer model calls} in Robo-Pi than in native Codex.
It submitted \textbf{40.1\% more action sequences}.
\item Across all 180 tasks, Astra averaged slightly \textbf{more} calls in Robo-Pi than in native Codex.
\end{findings}

Across all 180 tasks, Astra averaged fewer model calls, less time, and lower cost per trial in both Codex settings.
Robo-Pi used fewer input tokens even when both harnesses had the same image limit (Table~\ref{tab:astra-full}).
The gap appeared even in the first request, which contained identical task instructions and no images.
It averaged 4{,}248 input tokens in Robo-Pi and 11{,}228 in Codex (Appendix~\ref{app:model-harness}).
Codex included coding instructions and several sets of tool definitions.
Robo-Pi gave Astra a single Python tool. Its program could call the operations available on each robot (Table~\ref{tab:robot-tools}).

\resultcaption{table}{Astra used fewer input tokens per trial but made more model calls in Robo-Pi than in either Codex setting. Requests, delay, token counts, and cost are means over 180 trials at medium effort. M and k denote millions and thousands of tokens. Cache gives the share of cached input tokens.}
\begin{table}[H]
\centering
\small
\caption{GPT-6.3 Astra on 180 tasks at medium effort. Requests, delay, tokens and cost are trial means.}
\label{tab:astra-full}
\setlength{\tabcolsep}{3pt}
\begin{tabular*}{\linewidth}{@{\extracolsep{\fill}}lrF{r}rF{r}rrr@{}}
\toprule
\tblhead{Harness} & \tblhead{Success (\%)} & \tblhead{Requests} & \tblhead{Delay (min)} & \tblhead{Input (M)} & \tblhead{Output (k)} & \tblhead{Cache (\%)} & \tblhead{Cost (\$)} \\
\midrule
Codex (native)    & 66.7 & 64.2 & 11.9 & 3.87 & 9.2 & 98.6 & 2.33 \\
Codex (20 images) & 64.4 & 62.8 & 11.7 & 3.08 & 8.3 & 97.8 & 2.08 \\
\tblfocus{Robo-Pi} & 68.3 & \tblfocus{65.3} & 13.2 & \tblfocus{2.43} & 9.5 & 94.0 & 2.46 \\
\bottomrule
\end{tabular*}
\end{table}

To measure routine interface work (Section~\ref{sec:action-feedback}), we counted the tool calls Astra needed to view its first camera images.
One model reply can request several tool calls.
On 50 RoboDojo tasks with identical starts in all three settings, the median was two in Robo-Pi and ten in Codex.
Robo-Pi let Astra display images directly in the Python workspace.
In Codex, Astra wrote images to disk and found that the OpenCV library was missing.

\begin{figure}[H]
  \centering
  \includegraphics[width=\linewidth]{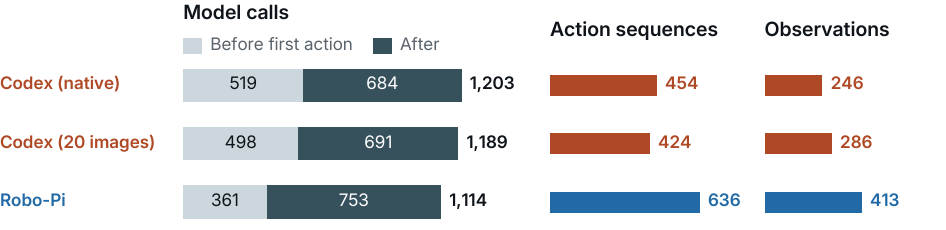}
  \caption{Across the 35 RoboDojo tasks it solved in all three settings, Astra made fewer model calls in Robo-Pi than in either Codex setting. Astra made fewer calls before the first action and more afterward. Observation totals count only requests for sensor data sent separately from actions.}
  \label{fig:astra-robodojo}
\end{figure}

\textbf{On the 35 RoboDojo tasks Astra solved in all three settings, its savings in model calls came entirely before the first action.}
Compared with native Codex, Astra made 158 fewer calls in Robo-Pi before acting and 69 more afterward, for a net saving of 89 calls (Figure~\ref{fig:astra-robodojo}).
Across those trials, Astra made 67.9\% more separate observation requests in Robo-Pi than in native Codex and submitted shorter action sequences.
An action sequence averaged 37.4 control steps in Robo-Pi, 49.0 in native Codex, and 54.8 in Codex with the 20-image limit.
With both harnesses limited to 20 images per request on these 35 tasks, Astra submitted 50.0\% more action sequences with 6.3\% fewer model calls in Robo-Pi than in Codex.

A program can use a fresh observation to correct a motion or pass the result to the model for replanning (Section~\ref{sec:method}).
The counts alone cannot tell us how often the program made a correction without another model reply.

\begin{figure}[H]
  \centering
  \includegraphics[page=2,width=\linewidth]{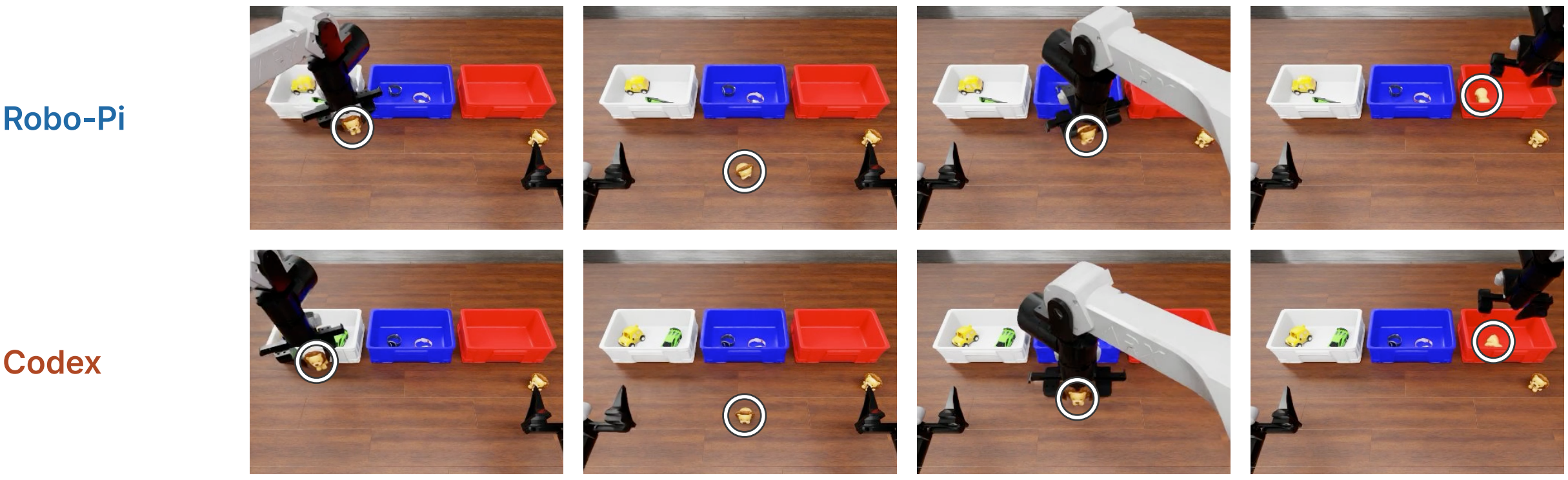}
  \caption{In both harnesses, Astra set down the circled toy with its left arm and picked it up with its right. Under the same 20-image limit, the full Robo-Pi run used 26.6\% fewer input tokens than the Codex run.}
  \label{fig:astra-sorting}
\end{figure}

\Needspace{6\baselineskip}
On a RoboDojo sorting task, Astra used the same two-arm handoff in both harnesses under the 20-image limit (Figure~\ref{fig:astra-sorting}).
In Codex, it wrote code to locate the toy in 3D and compute joint targets.
In Robo-Pi, it reused a function from an earlier cell to locate the toy and called the robot's inverse kinematics solver.
\par\nopagebreak %

\resultheadingstyle
\subsection{Which robot tools can the model replace?}
\label{sec:ablations}
\label{sec:abl-tools-observations}

We removed one optional tool group at a time and tested Gemini and Sol on 54 RoboDojo tasks at medium effort (Table~\ref{tab:robot-tools}).
We matched each run to a trial in the full harness with the same model, task, seed, mode, and time limit.\footnote{In both settings, Robo-Pi sends requests to Sol through the Codex gateway.
With all tools, Sol solved 26 tasks through this gateway and 15 through Azure in Table~\ref{tab:full-suite} (Appendix~\ref{app:ablation-details}).}
We first removed the spatial helpers (Section~\ref{sec:robot-tools}) but kept depth maps and camera calibration.
The models could still write their own code to locate objects in 3D, as Astra did in Codex.

\begin{findings}{3}{Robot tools}
  {The value of a robot tool depends on how well the model can replace it.}
\item Without spatial helpers, Gemini solved \textbf{12 fewer} RoboDojo tasks and Sol solved \textbf{four fewer}.
\item On the 18 tasks it solved in both settings, Sol made \textbf{12.2\% more model calls} and used \textbf{16.3\% more input tokens} without spatial helpers.
\end{findings}

\begin{figure}[H]
  \centering
  \includegraphics[width=\linewidth]{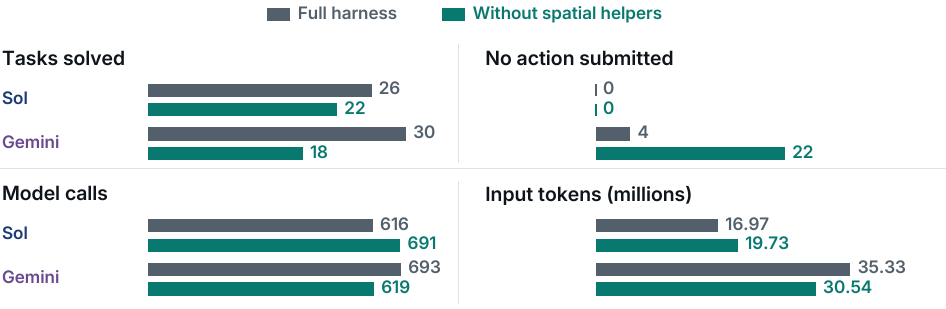}
  \caption{On 50 matched RoboDojo starts, Gemini took no action in 22 trials without spatial helpers and four with them. Sol acted on all 50 with and without helpers. We count successes on 54 tasks at medium effort. Calls and tokens cover tasks solved in both settings (18 for Sol and 13 for Gemini).}
  \label{fig:spatial-helpers-robodojo}
\end{figure}

Without spatial helpers, both models wrote code to map pixels to 3D points on all 54 tasks.
Gemini often failed before submitting a single action.
On the 50 tasks with matching initial states, Gemini took no action in 22 trials without helpers and four with them.
Sol acted on all 50 tasks with and without helpers (Figure~\ref{fig:spatial-helpers-robodojo}).
On shared successes, removing the helpers increased model calls and input tokens for Sol (18 tasks) and decreased both for Gemini (13 tasks).

\begin{figure}[H]
  \centering
  \includegraphics[page=3,width=\linewidth]{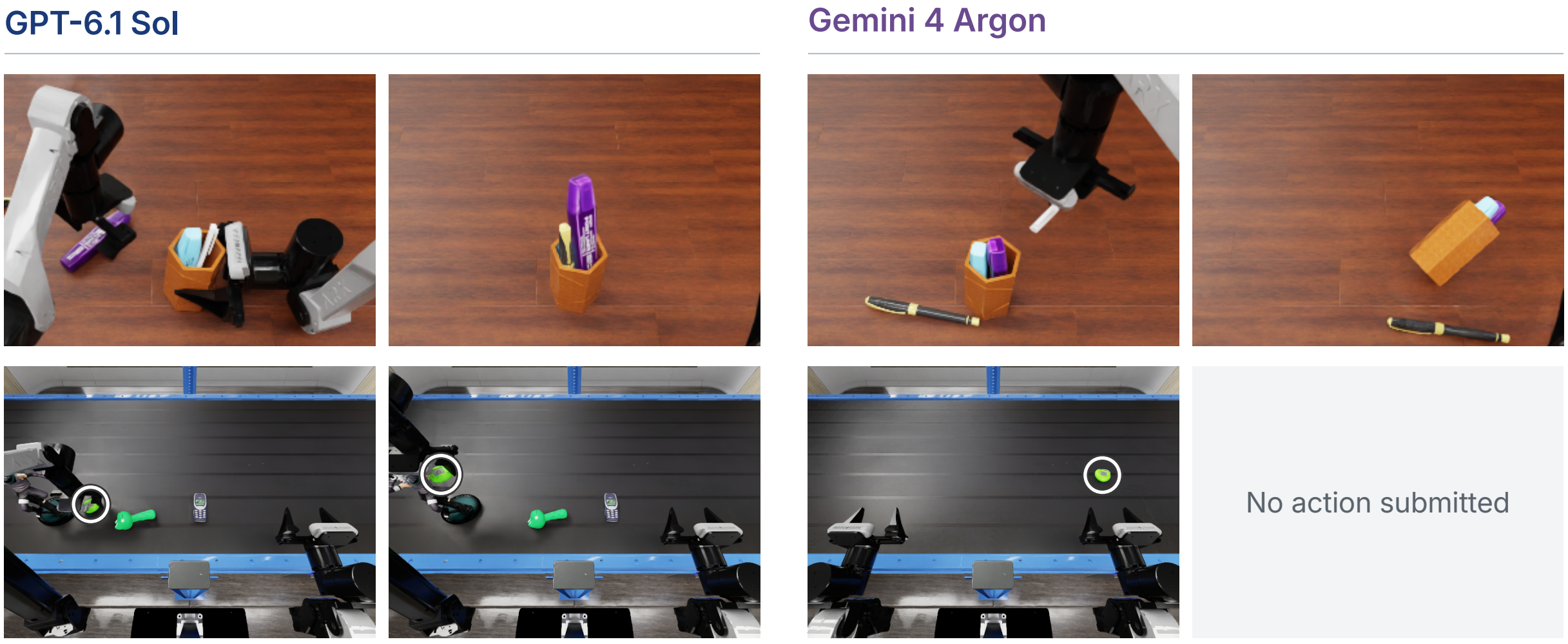}
  \caption{Without spatial helpers, Sol completed both RoboDojo tasks and Gemini completed neither. Sol steadied the pen holder (top), while Gemini placed two markers before the holder tipped over. On the conveyor (bottom), Sol lifted the circled target. Gemini located it but timed out before acting. In separate trials with helpers, both models lifted the target and neither filled the holder.}
  \label{fig:spatial-helper-cases}
\end{figure}

Without spatial helpers, Gemini's estimate of the pen holder's center shifted by 13.0\,cm horizontally (Figure~\ref{fig:spatial-helper-cases}).
Its program had overwritten a grid of image pixels with the robot's pose.
When the next 3D calculation failed, Gemini rebuilt the grid and narrowed the search before estimating the center again.
Sol located the rim by color and height and reused the same center for successive placements.
On the conveyor, both models located the moving target in 3D, but only Sol tracked and lifted it.
Gemini spent about 3,270 seconds of its one-hour budget on model requests and retries and timed out before sending an action.

Gemini replaced the kinematics tools more successfully than the action tools.
We restored the spatial helpers, then removed either the forward and inverse kinematics tools or the tools for planning and executing motions.
In both cases, the program could still send control steps through the core tool \mbox{\texttt{submit\_actions}} (Table~\ref{tab:robot-tools}).
Without Robo-Pi's kinematics tools, Gemini called the robot's inverse kinematics solver directly or wrote its own.
It solved 29 of 54 tasks, one fewer than with all tools.
Without action tools, Gemini solved 14 tasks.
Sol solved 26 with or without the action tools.

\paragraph{Choosing when to use a tool.}\label{sec:abl-guidance}
A skill can suggest a check, and a tool can help the program perform it (Section~\ref{sec:general-skills}).
We tested guidance and tool access separately on 43 \mbox{HumanCLAW} sitting tasks.
The \texttt{seat-and-settle} skill recommends retrieving an earlier first-person view.
We first kept the \texttt{recall\_ego} tool available and varied whether Gemini had access to skills.

Gemini used \texttt{recall\_ego} in 33 trials with skills enabled and two without.
On all seven tasks with different outcomes, Gemini succeeded only with skills.
We cannot attribute those outcomes to the recommendation alone.
Disabling skills also removed the index, the instruction reader, and the requirement to consult a skill before acting.

\textbf{Gemini solved fewer sitting tasks without the recall tool even though it could still access saved images.}
We then kept the guidance in place and removed only \texttt{recall\_ego}.
Gemini solved 18 of the 43 tasks with the tool and 13 without it.

\Needspace{12\baselineskip}
\subsection{How does reasoning effort affect execution?}
\label{sec:abl-budget}

We restored Robo-Pi's default tools and skills and varied the reasoning effort per reply.
A higher success rate could reflect more accurate motions or fewer trials cut short by a failed request.
For Sol, we measured how closely the robot followed the program's commands.
For Gemini, we counted trials that ended when a model request failed.

\begin{figure}[H]
  \centering
  \includegraphics[width=\linewidth]{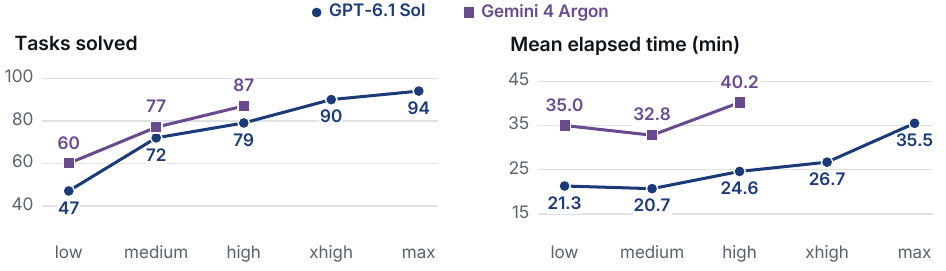}
  \caption{At high effort, both models solved more tasks than at medium effort but took longer on average.}
  \label{fig:effort}
\end{figure}

We tested Gemini and Sol at low, medium, and high effort on all 180 tasks under the same one-hour limit.
We also tested Sol at xhigh and max (Figure~\ref{fig:effort}).\footnote{To use the same gateway at each effort level on RoboCasa365, we replace Sol's November run (32 successes) with its December run (35).
This raises Sol's medium-effort baseline from 69 successes in Table~\ref{tab:full-suite} to 72.}

\begin{findings}{4}{Reasoning effort}
  {Solving more tasks at higher reasoning effort does not by itself demonstrate better robot control.}
\item \textbf{Sol.} On 44 RoboDojo tasks with matching starts and motion logs, at least one arm missed a target by over 1\,cm in 34.5\% of submissions at medium effort and 19.7\% at xhigh.
\item \textbf{Gemini.} Model request failures ended 27 trials at medium effort and nine at high effort.
\end{findings}

\textbf{Sol made fewer large motion errors even on tasks it still failed.}
An arm can reach its target even when the object stays in place (Section~\ref{sec:closed-loop-execution}).
To measure how closely each arm followed the program's commands, we compared the requested and measured end-effector positions at each waypoint.
For each action submission, we recorded the largest error across both arms and all waypoints.

\begin{figure}[H]
  \centering
  \includegraphics[width=\linewidth]{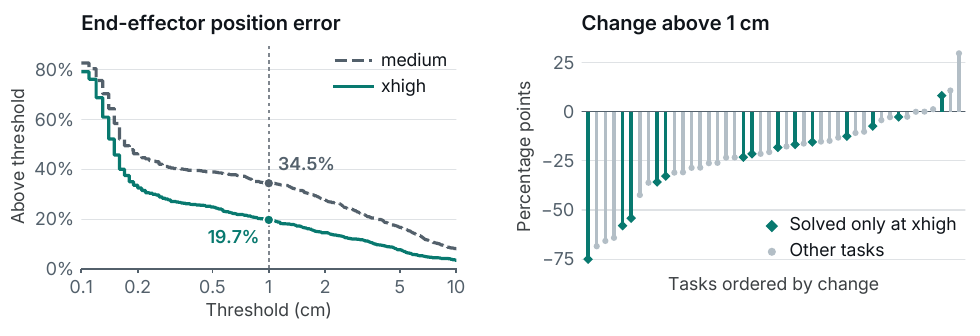}
  \caption{From medium to xhigh effort, Sol's rate of errors above 1\,cm fell on 38 of 44 RoboDojo tasks. We use the largest position error across both arms and all waypoints in each submission. The left panel pools 1,849 medium and 1,790 xhigh submissions. The right shows changes per task (xhigh minus medium).}
  \label{fig:sol-motion-error}
\end{figure}

We focused on RoboDojo, which accounted for Sol's entire net gain from 72 successes at medium effort to 90 at xhigh.
Of 51 tasks with matching starts, 44 had motion logs at both levels.
The share of submissions with errors above 1\,cm fell on 38 of these, including 16 of the 17 Sol failed at both levels (Figure~\ref{fig:sol-motion-error}).

\textbf{Gemini's gains coincided with fewer interrupted replies.}
It solved 77 of 180 tasks at medium effort and 87 at high effort.
In all but one trial that ended in a request failure, the reply stopped midstream.
On the 148 tasks where neither run ended mid-reply, Gemini solved 71 at each level.
We cannot tell how many interrupted trials would have succeeded.
An interrupted reply can end a trial without a stop request for the core to check (Section~\ref{sec:general-skills}).

\section{Related Work}
\label{sec:related-work}

\paragraph{Interfaces and delegation.}
\revision{Our comparisons across harnesses build on evidence that a coding agent's interface affects which software tasks it solves~\citep{yang2024sweagent,wang2024openhands}.
For robot control, we hold the model and task fixed across Robo-Pi, Pi~\citep{anonymousXXXXpi}, Codex~\citep{openai2026codex}, and Claude Code~\citep{npm2026anthropicaiclaudecode}.}

\revision{Robot programs can combine sensing and control~\citep{liang2022code,jin2026cario,si2026pyruacoder}.
HexaShell~\citep{gao2026hexashell} provides a common robot API, and MAESTRO~\citep{shi2025maestro} packages procedures as tools.
CaP-X~\citep{fu2026capx} and RUIBench~\citep{chen2026ruibench} study how the available commands affect success.
We remove tools to measure how well a model can replace them in Python and at what cost.}

\revision{Models can delegate subtasks to learned policies~\citep{lei2026towards,song2026emergeharness}.
X-Harness~\citep{lai2026toward} and PLAMI~\citep{pieri2026plami} study when to intervene as a policy controls the robot.
We use fixed EFE tasks~\citep{wang2026embodied-2} to study what a model can delegate to its own code.}

\paragraph{Feedback and interaction cost.}
\revision{Agents can return feedback to a planner, check a motion as it runs, or revisit a saved view.
Inner Monologue~\citep{huang2023inner} reports feedback to the planner.
Code-as-Monitor~\citep{zhou2024codeasmonitor} checks constraints during execution, and Auriga~\citep{wang2026auriga} checks motions against tolerances.
Earlier camera views can support later decisions~\citep{du2026embodiedbrain,che2026resight}.
Robo-Pi lets a program compare those views and correct the motion or report the result.}

\revision{Local checks and longer plans can reduce the need for model calls.
PyRUA-Lean~\citep{si2026fewer} checks and retries actions locally, returning selected observations.
SOLVE~\citep{li2026solve} plans several target poses at once.
Leet et al.~\citep{leet2026bitter} study how reasoning effort affects success, execution rate, and cost on physical arms.
We distinguish calls saved during setup from those saved after the first action.}

\section{Beyond Today's Robot-Use Agents}
\label{sec:discussion}
\label{sec:conclusion}

\revision{How much of a robot's apparent autonomy comes from what its environment does for it?
In Figure~\ref{fig:jar-lift-test}, the simulator paused after each lift, giving the model time to think.
A benchmark can also restore the scene after a failure.
What must a coding agent learn to do for itself when the physical world offers neither pause nor reset?}

\paragraph{\revision{What kind of harness does a robotics foundation model need?}}
\revision{Robo-Pi lets a language model call a learned robot policy as a tool.
What if the policy called the language model instead?
If a policy asks for help when it finds the destination occupied, who controls the robot while it waits? Are the instructions still valid when they arrive?}

\paragraph{\revision{Does a robot need a low-level controller at all?}}
\revision{Vision-language-action models already predict robot actions directly~\citep{kim2024openvla}.
If a jar slips between predictions, should a separate controller tighten the grip?
Even if the model could react just as fast, would we still want a controller that can override it?}

\paragraph{\revision{How often does a robot need to think?}}
\revision{A robot can adjust its grip repeatedly without revising its plan. One glimpse of the lid rising without the jar may change the whole plan. Can the robot learn when to reconsider?}

\paragraph{\revision{Can a robot change the problem it has to solve?}}
\revision{An action can change both timescale and reversibility (Section~\ref{sec:design-framework}). Lowering a slipping jar to the table buys time to plan a new grasp and limits the fall. When is that extra motion worth taking?}

\paragraph{\revision{Who resets the world?}}
\revision{A coding agent can often rerun a test from the same initial state.
For a robot, restoring that state can be harder than the original task.
The 20\,mm test lift in Figure~\ref{fig:jar-lift-test} left the robot close enough to try another grasp.
Would we rank agents differently if each had to clean up after its own failures and continue working in the same scene?}

\paragraph{\revision{Where should a robot's experience go?}}
\revision{Suppose a robot lifts a loose lid and leaves the jar on the table.
It could remember which jar has a loose lid, revise its grasp check to track the body of every jar, or update its policy.
A test of continual learning could give the robot a new jar the next day.
Does it check that the body rises too, and can it still handle jars it used to lift reliably?}

\revision{Sol used 48.8\% fewer input tokens per trial in Robo-Pi than in Codex at high effort, solving 160 versus 163 of 481 core tasks. Over a year in one kitchen, how much less time, computation, and human help should the hundredth delivery take than the first?}

\Needspace{5\baselineskip}
\bibliographystyle{unsrtnat}
\setlength{\bibsep}{2pt plus 0.5pt minus 0.5pt}
\bibliography{references}

\clearpage
\appendix
\newcommand{\comparisonRef}[1]{Figure~\ref{fig:#1}}
\newcommand{\comparisonFile}[1]{\input{figures/efe_results/#1}}
\newcommand{\kitchenCases}{%
\begin{figure}[H]
  \centering
  \includegraphics[page=5,width=\linewidth]{figures/efe_results/cases_v7.pdf}
  \caption{Final views of Gemini's kitchen trials at medium effort. The fish (circled) stayed in the fridge in \textbf{(a)}~Claude Code and reached the cutting board in \textbf{(b)}~Robo-Pi. \textbf{(c)}~On a separate broiling task, Gemini opened the toaster (boxed) instead of the built-in oven.}
  \label{fig:appendix-cases}
\end{figure}}

\AddToHookNext{file/pricing.tex/before}{%
  \setupedit{For all other models, we apply the rates in Table~\ref{tab:pricing} to the token counts logged for each request. The cache hit rate is the share of all input tokens served from cache across the reported trials.}\par
}

\AddToHookNext{file/full_suite_details.tex/before}{%
  \paragraph{\setupedit{Robot interface and scoring.}}
  \setupedit{The public EFE client serves fixed task instances. The agent receives the task instruction, images from calibrated cameras, and proprioceptive measurements. It has no access to privileged simulator state such as object poses. The agent issues commands through the robot's native control interface. The robot holds its last targets between commands. The simulator records the episode and applies the benchmark's success check during the run. A separate verifier reads the verdict without network access and assigns the official score.}\par
  \paragraph{\setupedit{Requests and delay.}}
  \setupedit{Each of the 1{,}440 model--task pairs in Table~\ref{tab:full-suite} contributes one scored trial with a recorded trajectory. We count each logical model request once and report provider retries separately. We measure delay from the start of the run to its end, including time spent waiting for model responses and executing code.}\par
  \paragraph{\setupedit{Model access.}}
  \setupedit{We called Gemini directly, the Claude models through a relay, and Qwen through OpenRouter. We used a gateway for GPT-6.3 Astra on all 180 tasks. For GPT-6 Astra, Sol, and Terra, we used a gateway for the 51 RoboCasa365 tasks and pinned Azure deployments for the remaining 129.}\par
}

\AddToHookNext{file/case_core_jar.tex/before}{\begin{table}[htbp]
  \centering
  \small
  \caption{GPT-6.1 Sol at high reasoning effort on all 481 EFE Standard core tasks. Token counts and API cost are means per trial. Cache hit rate is weighted by input tokens. Cost uses the same 480 tasks and per-request price schedule for both harnesses (Appendix~\ref{app:core-details}).}
  \label{tab:standard-core}
  \begin{tabular*}{\linewidth}{@{\extracolsep{\fill}}lF{r}F{r}rrr@{}}
    \toprule
    \tblhead{Harness} & \tblhead{Success (\%)} & \tblhead{Input (M)} & \tblhead{Output (k)} & \tblhead{Cache hit (\%)} & \tblhead{Cost (\$)} \\
    \midrule
    Robo-Pi & 33.3 & \tblfocus{10.62} & 71.6 & 97.5 & 2.55 \\
    Codex (EFE) & 33.9 & \tblfocus{20.74} & 89.2 & 99.1 & 3.93 \\
    \bottomrule
  \end{tabular*}
\end{table}
}
\AddToHookNext{file/case_core_jar.tex/after}{\begingroup
\paragraph{\setupedit{Input tokens by outcome and request.}}
\setupedit{Table~\ref{tab:core-input-savings} groups the 481 tasks by outcome.
For the 480 tasks with itemized usage, we paired the first request in each run, then the second, and so on until one run had no requests left.
Unpaired requests used 5.14 billion input tokens in Codex and 0.75 billion in Robo-Pi.
The difference accounted for 90.4\% of the net savings on these 480 tasks.}
\par
\begin{table}[H]
  \centering
  \small
  \color[HTML]{A32238}
  \caption{\textcolor[HTML]{A32238}{Mean input tokens per trial in millions for GPT-6.1 Sol at high effort. Each group's share of savings is its total input token difference between Codex and Robo-Pi divided by the difference across all 481 tasks.}}
  \label{tab:core-input-savings}
  \begin{tabular*}{\linewidth}{@{\extracolsep{\fill}}lrrrF{r}@{\tblendpad}}
    \toprule
    \tblhead{Solved by} & \tblhead{Tasks} & \tblhead{Codex} & \tblhead{Robo-Pi} & \tblhead{Share of savings (\%)} \\
    \midrule
    Both          & 109 &  8.16 &  4.69 &   7.8 \\
    \tblfocus{Neither}       & 267 & 27.50 & 14.09 &  \tblfocus{73.5} \\
    Robo-Pi only  &  51 & 17.80 &  6.01 &  12.4 \\
    Codex only    &  54 & 15.50 &  9.80 &   6.3 \\
    \midrule
    All tasks     & 481 & 20.74 & 10.62 & 100.0 \\
    \bottomrule
  \end{tabular*}
\end{table}
\endgroup

\begin{figure}[H]
  \centering
  \begin{tikzpicture}[x=\linewidth,y=-\linewidth,
      every node/.style={inner sep=0pt,outer sep=0pt,font=\figLabel,text=figInk},
      heading/.style={font=\figLabel\bfseries},
      panel/.style={font=\figHeading},
      value/.style={heading,text=white}]
    \foreach \pos/\titletext in {.20/Start,.43/Alignment,.66/Corner lift,.89/End}
      \node[panel] at (\pos,0) {\titletext};
    \foreach \rowpos/\harness/\tone/\prefix/\secondframe/\thirdframe/\lastframe in {
      .079/Robo-Pi/figRobo/robopi/6000/6100/6690,
      .213/Codex/figCodex/codex/880/1100/2223}{
      \node[heading,text=\tone,anchor=west] at (0,\rowpos) {\harness};
      \foreach \pos/\frameid in {.20/0,.43/\secondframe,.66/\thirdframe,.89/\lastframe}{
        \node at (\pos,\rowpos) {\includegraphics[viewport=0 0 848 480,clip,width=.22\linewidth]{figures/reframed/blanket_fold/\prefix-\frameid.png}};
      }
    }
    \begin{scope}[yshift=.052\linewidth]
      \draw[figRule] (0,.334) -- (1,.334);
      \node[panel,anchor=west] at (0,.358) {Input tokens (millions)};
      \fill[figEarly] (.425,.350) rectangle (.441,.366);
      \node[anchor=west] at (.45,.358) {Requests 1--161};
      \fill[figLate] (.697,.350) rectangle (.713,.366);
      \node[anchor=west] at (.722,.358) {Requests 162--348};
      \node[heading,anchor=west] at (0,.397) {Harness};
      \node[heading] at (.184,.397) {Action submissions};
      \node[heading] at (.342,.397) {Requests};
      \node[heading,anchor=east] at (1,.397) {Total};
      \draw[figGrid] (0,.413) -- (1,.413);
      \foreach \rowpos/\harness/\tone/\actions/\requests/\paired/\total in {
        .436/Robo-Pi/figRobo/201/161/17.47/17.47,
        .476/Codex/figCodex/109/348/14.04/63.85}{
        \node[heading,text=\tone,anchor=west] at (0,\rowpos) {\harness};
        \node at (.184,\rowpos) {\actions};
        \node at (.342,\rowpos) {\requests};
        \node[heading,anchor=east] at (1,\rowpos) {\total};
        \fill[figEarly] (.425,\rowpos-.016) rectangle ({.425+.5*\paired/63.85},\rowpos+.016)
          node[midway,heading] {\paired};
        \ifnum\requests>161
          \fill[figLate] ({.425+.5*\paired/63.85},\rowpos-.016) rectangle (.925,\rowpos+.016)
            node[midway,value] {49.81};
        \fi
      }
    \end{scope}
  \end{tikzpicture}
  \caption{\textcolor[HTML]{A32238}{Sol failed to fold the RoboARC blanket at high effort in both runs. During release, the left gripper in Robo-Pi and the right gripper in Codex lifted a corner. Replay frames are 0, 6000, 6100 and 6690 for Robo-Pi and 0, 880, 1100 and 2223 for Codex. The bars split input tokens at Robo-Pi's last request.}}
  \label{fig:core-blanket}
\end{figure}

}

\newcommand{\appendixToolResults}{%
  \setupedit{We tested eight design choices with Sol and Gemini. For Qwen, we removed spatial and action helpers separately. Net changes are gains minus losses (Figure~\ref{fig:paired-outcomes}).}\par
  \resultcaption{table}{Tool ablations on 180 tasks per row. Qwen ran at high effort. Parentheses show changes in tasks solved. Sol's three tool removals share the full control. With SAM3, Sol had matched controls for 129 GPU tasks, so we omit changes for RoboCasa365 and overall.}
  \begin{table}[!htb]
\centering
\small
\caption{Tool ablations on 180 tasks per row. Qwen ran at high effort. Parentheses give changes in tasks solved. The three Sol tool removals use the full control shown. For Sol with SAM3, 129 GPU tasks have same-route controls. We report the RoboCasa365 and overall success rates without a paired change.}
\label{tab:abl-tools}
\setlength{\tabcolsep}{\efeTable{1.75pt}{2.5pt}}
\begin{tabular*}{\linewidth}{@{\extracolsep{\fill}}llSSSSVNNN@{}}
\toprule
 &  & \multicolumn{10}{c}{\tblhead{Success rate (\%)}} & \multicolumn{3}{c}{\tblhead{Mean per trial}} \\
\cmidrule(lr){3-12}\cmidrule(l){13-15}
\tblhead{Model} & \tblhead{Variant} & \benchmarkrates & \trialmetrics \\
\midrule
\multirow{5}{*}{\tblhead{\shortstack[l]{GPT-6.1\\Sol}}}
 & Full harness & 48.1 &  & 68.6 &  & 30.9 &  & 20.0 &  & 45.6 &  & 58.9 & 23.8 & 0.64 \\
 & No spatial & 40.7 & \tblfocus{\dn{4}} & 60.8 & \dn{4} & 36.4 & \up{3} & 20.0 & \nc & 42.8 & \dn{5} & 57.4 & 23.8 & 0.60 \\
 & No action & 48.1 & \tblfocus{\nc} & 62.7 & \dn{3} & 34.5 & \up{2} & 10.0 & \dn{2} & 43.9 & \dn{3} & 57.7 & 23.9 & 0.61 \\
 & No optional & 44.4 & \dn{2} & 62.7 & \dn{3} & 40.0 & \up{5} & 25.0 & \up{1} & 46.1 & \up{1} & 58.5 & 24.0 & 0.61 \\
 & +SAM3 & 24.1 & \dn{2} & 56.9 &  & 36.4 & \up{2} & 15.0 & \dn{1} & 36.1 &  & 50.4 & 20.8 & 0.50 \\
\midrule
\multirow{5}{*}{\tblhead{\shortstack[l]{Gemini 4\\Argon}}}
 & Full harness & 55.6 &  & 51.0 &  & 34.5 &  & 10.0 &  & 42.8 &  & 62.5 & 32.8 & 4.33 \\
 & No spatial   & 33.3 & \tblfocus{\dn{12}} & 47.1 & \dn{2} & 30.9 & \dn{2} & 5.0 & \dn{1} & 33.3 & \dn{17} & 51.5 & 34.4 & 3.33 \\
 & No action    & 25.9 & \tblfocus{\dn{16}} & 39.2 & \dn{6} & 29.1 & \dn{3} & 5.0 & \dn{1} & 28.3 & \tblfocus{\dn{26}} & 52.2 & 34.0 & 3.46 \\
 & No optional  & 40.7 & \dn{8} & 47.1 & \dn{2} & 16.4 & \dn{10} & 10.0 & \nc & 31.7 & \dn{20} & 57.1 & 35.4 & 3.69 \\
 & +SAM3        & 48.1 & \dn{4} & 41.2 & \dn{5} & 29.1 & \dn{3} & 10.0 & \nc & 36.1 & \dn{12} & 60.5 & 30.5 & 3.87 \\
\midrule
\multirow{3}{*}{\tblhead{\shortstack[l]{Qwen4-\\35B-A3B}}}
 & Full harness & 3.7 &  & 11.8 &  & 7.3 &  & 10.0 &  & 7.8 &  & 114.5 & 23.4 & 0.11 \\
 & No spatial   & 1.9 & \dn{1} & 11.8 & \nc & 5.5 & \dn{1} & 10.0 & \nc & 6.7 & \dn{2} & 115.6 & 23.4 & 0.11 \\
 & No action    & 1.9 & \dn{1} & 11.8 & \nc & 1.8 & \dn{3} & 5.0 & \dn{1} & 5.0 & \dn{5} & 122.2 & 23.1 & 0.11 \\
\bottomrule
\end{tabular*}
\end{table}
}
\AddToHookNext{file/appendix_diagnostics.tex/before}{%
  \resultcaption{table}{Requests through the first action cover 169 Sol trials per setting. SAM3 shows the share of logged trials requesting masks, the share of successful responses with masks and mean service time per logged trial. One of 179 logged Sol trials requested and received a mask. Recall tracks \texttt{recall\_ego} use on HumanCLAW controls.}}

\AddToHookNext{file/case_sam3_pairs.tex/before}{%
  \par On the 19 tasks where Gemini requested masks, it solved ten with SAM3 enabled and ten with it disabled.
  The net loss of 12 tasks came from trials in which it never requested a mask.
  On the 129 tasks with matched controls, Sol solved nine only with SAM3 and ten only without it.\par}
\AddToHookNext{file/case_sam3_pairs.tex/after}{%
  \paragraph{Kinematics, recall and guidance.}
  Table~\ref{tab:abl-targeted} compares two tools on the tasks where they apply.
  Neither model used recall on the 12 navigation tasks, and disabling it left navigation outcomes unchanged.
  Across 180 tasks, removing general skills reduced successes by 11 for Sol and 15 for Gemini (Table~\ref{tab:abl-guidance}).
  Adding 19 skills from \href{https://github.com/google-deepmind/robotics-antigravity-plugin}{Google DeepMind's Robotics plugin} to the 35 built-in skills gave Sol one more success and Gemini 12 fewer.
  Replacing Pi's default prompt with instructions to use sensor feedback and verify completion reduced successes by seven for Sol and three for Gemini.

  \begin{table}[!htb]
\centering
\small
\caption{Targeted ablations on Standard tasks. Full and treatment entries are success rates (\%). Parentheses give changes in tasks solved. Each pair uses the same model and route.}
\label{tab:abl-targeted}
\setlength{\tabcolsep}{2.5pt}
\newcommand{\taskgroup}[3]{%
  \multicolumn{3}{c}{\efeTable{\tblhead{\shortstack{#1\\#2 (n = #3)}}}{#1 #2 ($n=#3$)}}}
\begin{tabular*}{\linewidth}{@{\extracolsep{\fill}}lNSNVNV@{}}
\toprule
 & \taskgroup{RoboDojo}{kinematics}{54} & \taskgroup{HumanCLAW}{navigation}{12} & \taskgroup{HumanCLAW}{sitting}{43} \\
\cmidrule(lr){2-4}\cmidrule(lr){5-7}\cmidrule(l){8-10}
\tblhead{Model} & \tblhead{Full} & \multicolumn{2}{c}{\tblhead{No IK/FK}} & \tblhead{Full} & \multicolumn{2}{F{c}}{\tblhead{No recall}} & \tblhead{Full} & \multicolumn{2}{F{c}}{\tblhead{No recall}} \\
\midrule
GPT-6.1 Sol & 48.1 & 50.0 & \up{1} & 8.3 & 8.3 & \nc & 37.2 & 32.6 & \tblfocus{\dn{2}} \\
Gemini 4 Argon & 55.6 & 53.7 & \dn{1} & 8.3 & 8.3 & \nc & 41.9 & 30.2 & \tblfocus{\dn{5}} \\
\bottomrule
\end{tabular*}
\end{table}

  \begin{table}[!htb]
\centering
\small
\caption{Guidance ablations on 180 tasks per row. Each Sol treatment follows its own full-harness control. Parentheses give the change in tasks solved on the same instances. Requests, delay and API cost are means per trial. Appendix~\ref{app:ablation-details} identifies the control routes.}
\label{tab:abl-guidance}
\setlength{\tabcolsep}{\efeTable{1.75pt}{2.5pt}}
\begin{tabular*}{\linewidth}{@{\extracolsep{\fill}}llSSSSVNNN@{}}
\toprule
 &  & \multicolumn{10}{c}{\tblhead{Success rate (\%)}} & \multicolumn{3}{c}{\tblhead{Mean per trial}} \\
\cmidrule(lr){3-12}\cmidrule(l){13-15}
\tblhead{Model} & \tblhead{Variant} & \benchmarkrates & \trialmetrics \\
\midrule
\multirow{6}{*}{\tblhead{\shortstack[l]{GPT-6.1\\Sol}}}
 & Full (prompt) & 27.8 &  & 68.6 &  & 34.5 &  & 15.0 &  & 40.0 &  & 50.6 & 19.4 & 0.49 \\
 & Embodied & 25.9 & \dn{1} & 62.7 & \dn{3} & 30.9 & \dn{2} & 10.0 & \dn{1} & 36.1 & \dn{7} & 51.1 & 18.7 & 0.49 \\
\efeTable{\addlinespace[2pt]}{}
 & Full (skills) & 27.8 &  & 68.6 &  & 36.4 &  & 10.0 &  & 40.0 &  & 50.0 & 20.7 & 0.47 \\
 & \tblfocus{No skills} & 22.2 & \dn{3} & 72.5 & \up{2} & 18.2 & \dn{10} & 10.0 & \nc & 33.9 & \tblfocus{\dn{11}} & 52.5 & 21.6 & 0.48 \\
\efeTable{\addlinespace[2pt]}{}
 & Full (GDM) & 48.1 &  & 68.6 &  & 30.9 &  & 20.0 &  & 45.6 &  & 58.9 & 23.8 & 0.64 \\
 & GDM skills & 44.4 & \dn{2} & 70.6 & \up{1} & 36.4 & \up{3} & 15.0 & \dn{1} & 46.1 & \up{1} & 59.1 & 25.4 & 0.67 \\
\midrule
\multirow{4}{*}{\tblhead{\shortstack[l]{Gemini 4\\Argon}}}
 & Full harness    & 55.6 &  & 51.0 &  & 34.5 &  & 10.0 &  & 42.8 &  & 62.5 & 32.8 & 4.33 \\
 & Embodied        & 51.9 & \dn{2} & 56.9 & \up{3} & 27.3 & \dn{4} & 10.0 & \nc & 41.1 & \dn{3} & 60.4 & 31.0 & 4.15 \\
 & \tblfocus{No skills}       & 42.6 & \dn{7} & 49.0 & \dn{1} & 21.8 & \dn{7} & 10.0 & \nc & 34.4 & \tblfocus{\dn{15}} & 63.8 & 29.4 & 3.75 \\
 & GDM skills     & 46.3 & \dn{5} & 41.2 & \dn{5} & 30.9 & \dn{2} & 10.0 & \nc & 36.1 & \dn{12} & 63.6 & 28.5 & 3.92 \\
\bottomrule
\end{tabular*}
\end{table}

  \FloatBarrier
  \paragraph{Images per request.}
  Both models solved the most tasks at their default caps, 50 for Sol and 20 for Gemini (Table~\ref{tab:image-budget}).
  When we reduced Sol's cap from 50 to five images, mean input remained near 1.51 million tokens per trial.
  The cache hit rate fell from 94.0\% to 74.0\%, and mean estimated API cost rose from \$0.47 to \$1.20.

  \resultcaption{table}{Image limits per request. Bold limits mark each model's default setting. Parentheses show changes in tasks solved on matched trials. We report trial means for images per answered request, input tokens (millions) and API cost (USD). Cache is the percentage of input tokens served from cache.}
  \begin{table}[!htb]
\centering
\small
\caption{Image-window ablation. The release cap ($^\dagger$) is the control. Parentheses give changes in tasks solved on matched trials. Images is the trial mean of images per answered model request. Cache is weighted by input tokens.}
\label{tab:image-budget}
\setlength{\tabcolsep}{\efeTable{1.75pt}{2.5pt}}
\newcommand{\defaultcap}[1]{\efeTable{\tblfocus{#1}}{#1$^\dagger$}}
\efeTable%
  {\begin{tabular*}{\linewidth}{@{\extracolsep{\fill}}lrSSSSVrrrr@{}}}
  {\begin{tabular*}{\linewidth}{@{\extracolsep{\fill}}llSSSSScccc@{}}}
\toprule
 &  & \multicolumn{10}{c}{\tblhead{Success rate (\%)}} & \multicolumn{4}{c}{\tblhead{Mean per trial}} \\
\cmidrule(lr){3-12}\cmidrule(l){13-16}
\tblhead{Model} & \tblhead{Cap} & \benchmarkrates & \efeTable{\tblhead{Imgs.} & \tblhead{Input} & \tblhead{Cache} & \tblhead{USD}}{Images & Input (M) & Cache (\%) & Cost (\$)} \\
\midrule
\multirow{4}{*}{\tblhead{\shortstack[l]{GPT-6.1\\Sol}}}
 & 5 & 20.4 & \dn{4} & 64.7 & \dn{2} & 32.7 & \dn{2} & 15.0 & \up{1} & 36.1 & \dn{7} & 2.7 & 1.51 & 74.0 & 1.20 \\
 & 10 & 25.9 & \dn{1} & 58.8 & \dn{5} & 32.7 & \dn{2} & 10.0 & \nc & 35.6 & \dn{8} & 4.7 & 1.56 & 86.0 & 0.79 \\
 & 20 & 31.5 & \up{2} & 60.8 & \dn{4} & 25.5 & \dn{6} & 10.0 & \nc & 35.6 & \dn{8} & 8.2 & 1.73 & 91.5 & 0.64 \\
 & \defaultcap{50} & 27.8 &  & 68.6 &  & 36.4 &  & 10.0 &  & \tblfocus{40.0} &  & 14.6 & 1.51 & 94.0 & 0.47 \\
\midrule
\multirow{4}{*}{\tblhead{\shortstack[l]{Gemini 4\\Argon}}}
 & 5  & 53.7 & \dn{1} & 49.0 & \dn{1} & 25.5 & \dn{5} & 15.0 & \up{1} & 39.4 & \dn{6} & 2.9 & 3.04 & 41.0 & 4.15 \\
 & 10 & 46.3 & \dn{5} & 60.8 & \up{5} & 25.5 & \dn{5} & 10.0 & \nc & 40.0 & \dn{5} & 4.6 & 3.07 & 42.5 & 4.11 \\
 & \defaultcap{20} & 55.6 &  & 51.0 &  & 34.5 &  & 10.0 &  & \tblfocus{42.8} &  & 6.8 & 3.18 & 41.2 & 4.33 \\
 & 50 & 40.7 & \dn{8} & 45.1 & \dn{3} & 27.3 & \dn{4} & 5.0 & \dn{1} & 33.9 & \dn{16} & 9.8 & 2.82 & 37.7 & 4.00 \\
\bottomrule
\end{tabular*}
\end{table}

  \paragraph{Reasoning effort by benchmark.}
  Table~\ref{tab:gemini-effort} breaks down the results in Figure~\ref{fig:effort}.
  Sol solved 18 more RoboDojo tasks at xhigh than at medium effort.
  Across the other benchmarks, one more success on HumanCLAW offset one fewer on RoboCasa365.
  \begin{table}[!htb]
\centering
\small
\caption{Reasoning effort on the same 180 tasks for each model. Parentheses give the change in tasks solved relative to medium effort. Requests, delay and API cost are means per trial.}
\label{tab:gemini-effort}
\setlength{\tabcolsep}{\efeTable{1.75pt}{2.5pt}}
\begin{tabular*}{\linewidth}{@{\extracolsep{\fill}}llSSSSVNNN@{}}
\toprule
 &  & \multicolumn{10}{c}{\tblhead{Success rate (\%)}} & \multicolumn{3}{c}{\tblhead{Mean per trial}} \\
\cmidrule(lr){3-12}\cmidrule(l){13-15}
\tblhead{Model} & \tblhead{Effort} & \benchmarkrates & \trialmetrics \\
\midrule
\multirow{5}{*}{\tblhead{\shortstack[l]{GPT-6.1\\Sol}}}
 & low & 14.8 & \dn{7} & 39.2 & \dn{15} & 30.9 & \dn{3} & 10.0 & \nc & 26.1 & \dn{25} & 40.1 & 21.3 & 0.28 \\
 & medium & 27.8 &  & 68.6 &  & 36.4 &  & 10.0 &  & 40.0 &  & 50.0 & 20.7 & 0.47 \\
 & high & 46.3 & \up{10} & 60.8 & \dn{4} & 36.4 & \nc & 15.0 & \up{1} & 43.9 & \up{7} & 65.7 & 24.6 & 0.81 \\
 & xhigh & 61.1 & \tblfocus{\up{18}} & 66.7 & \dn{1} & 38.2 & \up{1} & 10.0 & \nc & 50.0 & \tblfocus{\up{18}} & 67.1 & 26.7 & 0.96 \\
 & max & 61.1 & \up{18} & 68.6 & \nc & 41.8 & \up{3} & 15.0 & \up{1} & 52.2 & \up{22} & 71.1 & 35.5 & 1.35 \\
\midrule
\multirow{3}{*}{\tblhead{\shortstack[l]{Gemini 4\\Argon}}}
 & low    & 42.6 & \dn{7} & 45.1 & \dn{3}  & 21.8 & \dn{7} & 10.0 & \nc    & 33.3 & \dn{17} & 55.6 & 35.0 & 3.63 \\
 & medium & 55.6 &        & 51.0 &         & 34.5 &        & 10.0 &        & 42.8 &         & 62.5 & 32.8 & 4.33 \\
 & high   & 63.0 & \up{4} & 62.7 & \up{6}  & 32.7 & \dn{1} & 15.0 & \up{1} & 48.3 & \up{10} & 61.1 & 40.2 & 5.79 \\
\bottomrule
\end{tabular*}
\end{table}

  \FloatBarrier
}

\AddToHookNext{file/harness_paired_traces.tex/before}{%
  \setupedit{We selected 19 tasks from RoboDojo and 20 from each of the other three benchmarks in the full suite. At medium effort, the four harnesses ran all 79 tasks with each of the three models, giving 948 scored trials. We also ran Sol and Gemini at low and high effort.}\par
  \setupedit{In Codex, Claude Code, and Pi, the agent used shell and file tools to write and run Python code against the public EFE client. We matched trials by model and requested reasoning effort. The same requested effort can map to different provider settings across harnesses.}\par
  \par Table~\ref{tab:harness-medium} includes all 79 outcomes for Opus.
  Its input, output, cache and cost averages use the 78 tasks with complete logs.\par
  \begin{table}[!htb]
\centering
\small
\caption{Four harnesses on the same 79 EFE tasks at medium reasoning effort. Each row contains one trial per task. Requests, delay, tokens and API cost are means per trial. Cache is the share of input tokens read from cache.}
\label{tab:harness-medium}
\setlength{\tabcolsep}{2.6pt}
\efeTable{}{\renewcommand{\arraystretch}{1.07}}
\begin{tabular*}{\linewidth}{@{\extracolsep{\fill}}GlF{r}rrF{r}rrr@{}}
\toprule
\tblhead{Model} & \tblhead{Harness} & \tblhead{Solved} & \tblhead{Requests} & \tblhead{Delay (min)} & \tblhead{Input (M)} & \tblhead{Output (k)} & \tblhead{Cache (\%)} & \tblhead{Cost (\$)} \\
\midrule
Gemini 4 Argon & \tblfocus{Robo-Pi} & 24 & 76.8 & 37.8 & \tblfocus{4.34} & 62.8 & 43.0 & 5.76 \\
 & Codex & 22 & 94.5 & 39.6 & 8.65 & 76.1 & 86.7 & 3.82 \\
 & Claude Code & 20 & 70.2 & 34.2 & 6.65 & 69.7 & 81.5 & 3.70 \\
 & Pi & 19 & 74.4 & 40.3 & 5.46 & 56.8 & 85.6 & 2.60 \\
\addlinespace[3pt]
GPT-6.1 Sol & \tblfocus{Robo-Pi} & 26 & 65.8 & 23.9 & \tblfocus{2.78} & 16.3 & 94.9 & 0.75 \\
 & Codex & 26 & 126.3 & 28.8 & 10.10 & 51.2 & 90.9 & 3.73 \\
 & Claude Code & 20 & 194.7 & 28.6 & 17.61 & 46.3 & 96.0 & 3.98 \\
 & Pi & 18 & 137.8 & 30.1 & 7.05 & 25.8 & 92.4 & 2.25 \\
\addlinespace[3pt]
Claude Opus 5.5 & \tblfocus{Robo-Pi} & 15 & 66.6 & 27.4 & \tblfocus{2.53} & 54.5 & 95.6 & 2.12 \\
 & Codex & 24 & 85.9 & 22.4 & 4.83 & 66.2 & 98.7 & 2.59 \\
 & Claude Code & 22 & 57.4 & 14.7 & 4.03 & 34.9 & 98.2 & 1.85 \\
 & Pi & 18 & 86.2 & 26.4 & 3.89 & 74.2 & 97.9 & 2.66 \\
\bottomrule
\end{tabular*}
\end{table}
}

\AddToHookNext{file/case_drain_veggies.tex/before}{%
  \begingroup
  \captionsetup{skip=5pt}
  \setlength{\textfloatsep}{11pt plus 2pt minus 2pt}
}
\AddToHookNext{file/case_drain_veggies.tex/after}{\FloatBarrier\endgroup}
\AddToHookNext{file/model_harness.tex/after}{%
  \paragraph{Gemini in Antigravity.}
  We matched public Antigravity CLI traces with Robo-Pi runs on 58 EFE tasks at high effort (Table~\ref{tab:antigravity}).
  Gemini solved 21 tasks in Antigravity and 20 in Robo-Pi.
  On all 16 tasks solved in both harnesses, Gemini used fewer input tokens in Robo-Pi (see Figure~\ref{fig:case-fold-clothes} for an example).
  Across the 58 tasks, Antigravity had the shorter reported mean delay and lower estimated cost at the observed cache hit rates.
  The cost ranking reversed when we repriced both sets of logged tokens at an assumed 88\% cache hit rate.

  \begin{table}[H]
\centering
\small
\caption{Gemini 4 Argon on 58 EFE tasks with Antigravity traces. Antigravity reports model turns and episode delay. The last column prices logged tokens at an 88\% cache hit rate.}
\label{tab:antigravity}
\setlength{\tabcolsep}{\efeTable{2.5pt}{3pt}}
\begin{tabular*}{\linewidth}{@{\extracolsep{\fill}}l*{6}{N}F{N}F{N}@{\tblendpad}}
\toprule
 &  & \multicolumn{7}{c}{\tblhead{Mean per trial}} \\
\cmidrule(l){3-9}
\tblhead{Configuration} & \tblhead{Solved} & \tblhead{Requests} & \tblhead{Delay (min)} & \tblhead{Input (M)} & \tblhead{Output (k)} & \tblhead{Cache (\%)} & \tblhead{Cost (\$)} & \tblhead{Cost at 88\% (\$)} \\
\midrule
Antigravity, high & 21 & 89.8 & 45.6 & 10.67 & 164.9 & 95.5 & \tblfocus{3.62} & \tblfocus{5.15} \\
Robo-Pi, medium   & 17 & 85.8 & 44.0 & 5.11 & 77.8 & 41.6 & 6.96 & 2.45 \\
Robo-Pi, high     & 20 & 75.9 & 50.5 & 4.69 & 112.2 & 28.4 & \tblfocus{7.97} & \tblfocus{2.66} \\
\bottomrule
\end{tabular*}
\end{table}

  \FloatBarrier
}

\AddToHookNext{file/case_fold_clothes.tex/after}{%
  \paragraph{Checking a laptop lift before moving.}
  In a separate pair of trials from the introduction, Gemini used depth and inverse kinematics in both Robo-Pi and Claude Code (Figure~\ref{fig:case-store-laptop}).
  In Robo-Pi, its program checked whether any of the laptop's four corners would hit the box or riser.
  After placement, the program checked that the laptop stood upright in the rack.\par
\begin{figure}[H]
  \centering
  \includegraphics[page=4,width=\linewidth]{figures/efe_results/cases_v7.pdf}
  \caption{In Robo-Pi, Gemini predicted that a laptop corner would hit the box, changed the lift direction and placed the laptop upright in the rack in 436 of 800 control steps. In Claude Code, the laptop slipped off the riser during the first grasp and the trial timed out. Circles mark the rack. Both trials used high reasoning effort.}
  \label{fig:case-store-laptop}
\end{figure}}

\long\def\fullAppendixOpening#1\input{%
  \def\pricingIntro{#1}%
  \patchcmd{\pricingIntro}
    {Sections~\ref{sec:results} and~\ref{sec:ablations}}
    {Section~\ref{sec:results}}{}{\PackageWarning{efe}{Check the section reference in Appendix A}}%
  \pricingIntro\input}
\makeatletter
\newcommand{\inputFullAppendix}{\expandafter\fullAppendixOpening\section*{Appendix}
\label{app:appendix}

\section{API Pricing}
\label{app:pricing}

Table~\ref{tab:pricing} lists the rates for Sections~\ref{sec:results} and~\ref{sec:ablations}. We sum OpenRouter's per-request charges for Qwen. Across the full suite and both ablations, 96.7\% of priced requests used rates of \$0.06 per million uncached input tokens, \$0.003 per million cached input tokens and \$0.35 or \$0.36 per million output tokens.

\begin{table}[H]
\centering
\small
\caption{API rates in US dollars per million tokens. We use the same logged rates for all three GPT-6.3 Astra runs. For the other GPT models, Gemini and Opus, we use published standard-tier rates from 15 November 2026. Sonnet uses Anthropic's published rates. A dash indicates no reads or no separate write charge. Reasoning tokens count as output. Above 272k input tokens per request, GPT-6 Astra, Sol and Terra incur twice the input and cache rates and 1.5 times the output rate.}
\label{tab:pricing}
\newcommand{\commonrate}[1]{\efeTable{\cellcolor{spabg}}{}#1}
\newcommand{\norate}{\multicolumn{1}{c}{--}}
\efeTable%
  {\begin{tabular*}{\linewidth}{@{\extracolsep{\fill}}lD{.}{.}{2.3}D{.}{.}{1.6}D{.}{.}{2.2}D{.}{.}{2.3}@{\tblendpad}}}
  {\begin{tabular}{@{}lcccc@{}}}
\toprule
\tblhead{Model} & \multicolumn{1}{c}{\tblhead{Uncached input}} & \multicolumn{1}{c}{\tblhead{Cache read}} & \multicolumn{1}{c}{\tblhead{Cache write}} & \multicolumn{1}{c@{\tblendpad}}{\tblhead{Output}} \\
\midrule
GPT-6.3 Astra & 8.00 & 0.40 & \norate & 40.00 \\
GPT-6 Astra & 10.00 & 1.00 & 12.50 & 50.00 \\
GPT-6.1 Sol & 2.00 & 0.10 & 2.50 & 10.00 \\
GPT-6.1 Terra & 1.00 & 0.05 & 1.25 & 5.00 \\
Claude Opus 5.5 & 4.00 & 0.20 & 5.00 & 20.00 \\
Claude Sonnet 5.5 & 2.00 & 0.10 & 2.50 & 10.00 \\
Gemini 4 Argon & 2.00 & 0.10 & 0.00 & 10.00 \\
\midrule
\multirow{6}{*}{\tblfocus{Qwen4-35B-A3B}}
 & 0.024 & 0.0012   & \norate & 0.144 \\
 & 0.039 & 0.002925 & \norate & 0.290 \\
 & 0.040 & \norate & \norate & 0.300 \\
 & \commonrate{0.060} & \commonrate{0.003} & \norate & \commonrate{0.350} \\
 & \commonrate{0.060} & \commonrate{0.003} & \norate & \commonrate{0.360} \\
 & 0.120 & 0.006    & \norate & 0.720 \\
\bottomrule
\efeTable{\end{tabular*}}{\end{tabular}}
\end{table}

\providecommand{\panelref}[2]{\ref{#1}#2}
\providecommand{\comparisonRef}[1]{Table~\ref{tab:#1}}
\providecommand{\comparisonFile}[1]{\input{tables/#1}}
\providecommand{\kitchenCases}{\input{figures/appendix_cases}}

\section{Full-Suite Results by Model}
\label{app:full-suite-details}

Of the 27 tasks solved by exactly one model, GPT-6.3 Astra solved 23, Gemini two, and GPT-6 Astra and Terra one each. Opus solved all 16 tasks that Sonnet solved. At least two other models solved each of Qwen's 14 successes. Tables~\ref{tab:full-benchmark-means} and~\ref{tab:full-task-families} break down the results. Costs for the GPT models and Sonnet include all attempts with reported usage. Opus token and cost means cover the 179 trials with complete records.

\begin{table}[!htb]
  \centering
  \small
\caption{Mean requests, delay (minutes) and API cost (USD) per trial on RoboDojo (54 trials), RoboCasa365 (51), HumanCLAW (55) and HumanoidBench (20). Opus cost on RoboCasa365 uses 50 fully logged trials.}
  \label{tab:full-benchmark-means}
  \setlength{\tabcolsep}{2pt}
  \efeTable%
  {\begin{tabular*}{\linewidth}{@{\extracolsep{\fill}}l*{3}{rF{r}r!{\hspace{5pt}}}rF{r}r@{}}}
  {\begin{tabular*}{\linewidth}{@{\extracolsep{\fill}}l*{12}{r}@{}}}
    \toprule
    & \multicolumn{3}{c}{\tblhead{RoboDojo}} & \multicolumn{3}{c}{\tblhead{RoboCasa365}} & \multicolumn{3}{c}{\tblhead{HumanCLAW}} & \multicolumn{3}{c}{\tblhead{HumanoidBench}} \\
    \cmidrule(lr){2-4}\cmidrule(lr){5-7}\cmidrule(lr){8-10}\cmidrule(l){11-13}
    \tblhead{Model} & \compactmetrics & \compactmetrics & \compactmetrics & \compactmetrics \\
    \midrule
    \tblfocus{GPT-6.3 Astra}   & 37.9 & \tblfocus{10.9} & 1.12 &  58.6 & \tblfocus{10.3} & 1.90 & 37.8 & \tblfocus{8.5} & 0.53 & 231.9 & \tblfocus{40.0} & 12.82 \\
    GPT-6 Astra     & 34.0 & 14.5 & 1.64 &  71.2 & 25.0 & 4.17 & 34.1 & 10.8 & 1.02 & 119.8 & 39.0 & 12.80 \\
    GPT-6.1 Sol     & 31.7 & 14.3 & 0.25 &  79.1 & 29.1 & 0.81 & 33.5 & 11.4 & 0.15 &  96.6 & 33.7 &  1.47 \\
    GPT-6.1 Terra   & 53.9 & 15.5 & 0.19 & 122.1 & 34.3 & 0.73 & 40.7 & 12.0 & 0.11 &  78.2 & 22.3 &  0.50 \\
    Claude Opus 5.5 & 52.3 & 32.7 & 1.82 &  96.0 & 28.1 & 3.06 & 44.4 & 12.1 & 0.89 &  53.5 & 26.1 &  1.85 \\
    Claude Sonnet 5.5 & 37.0 & 18.5 & 0.51 & 100.0 & 25.7 & 1.63 & 40.3 & 10.7 & 0.24 & 21.4 & 10.4 & 0.18 \\
    \tblfocus{Gemini 4 Argon}  & 60.9 & \tblfocus{34.5} & 4.72 &  77.1 & \tblfocus{36.0} & 5.12 & 34.4 & \tblfocus{21.8} & 1.66 & 107.4 & \tblfocus{50.8} &  8.62 \\
    \midrule
    Qwen4-35B-A3B   & 122.0 & 23.1 & 0.13 & 149.2 & 36.4 & 0.17 & 81.0 & 12.5 & 0.05 & 98.0 & 21.2 & 0.08 \\
    \bottomrule
  \end{tabular*}
\end{table}

\begin{table}[!htb]
  \centering
  \small
  \caption{Tasks solved by model, HumanCLAW task family, and full-suite evaluation mode. The last two columns divide total elapsed provider time, including retries, by the number of logical model requests and by total agent delay, respectively.}
  \label{tab:full-task-families}
  \begin{tabular*}{\linewidth}{@{\extracolsep{\fill}}lrrrrF{r}F{r}@{\tblendpad}}
    \toprule
    & \multicolumn{2}{c}{\tblhead{HumanCLAW}} & \multicolumn{2}{c}{\tblhead{Full suite}} & \multicolumn{2}{c}{\tblhead{Provider time}} \\
    \cmidrule(lr){2-3}\cmidrule(lr){4-5}\cmidrule(l){6-7}
    \tblhead{Model} & \tblhead{Sit /43} & \tblhead{Navigate /12} & \tblhead{Standard /169} & \tblhead{Realtime /11} & \tblhead{s/request} & \tblhead{\% of delay} \\
    \midrule
    \tblfocus{GPT-6.3 Astra}     & 21 & 1 & 119 & 4 &  \tblfocus{7.0} & \tblfocus{57.5} \\
    GPT-6 Astra       & 17 & 1 & 69 & 2 &  8.6 & 40.7 \\
    GPT-6.1 Sol       & 18 & 1 & 67 & 2 &  9.1 & 40.5 \\
    GPT-6.1 Terra     & 19 & 1 & 61 & 2 &  7.4 & 43.5 \\
    Claude Opus 5.5   &  6 & 1 & 50 & 2 &  9.0 & 38.2 \\
    Claude Sonnet 5.5 &  0 & 1 & 14 & 2 &  5.8 & 30.2 \\
    \tblfocus{Gemini 4 Argon}    & 18 & 1 & 76 & 1 & \tblfocus{25.5} & \tblfocus{81.1} \\
    \midrule
    Qwen4-35B-A3B     &  3 & 1 & 13 & 1 &  5.7 & 46.8 \\
    \bottomrule
  \end{tabular*}
\end{table}

\paragraph{Trial selection.}
We reran trials interrupted by infrastructure failures. After HTTP 503 errors in Gemini's RoboCasa365 run, we repeated all 51 tasks and used the rerun in Table~\ref{tab:full-suite}. For GPT-6.3 Astra, we used the seven accepted Robo-Pi reruns in place of the original trials.

\paragraph{Paired outcomes.}
We applied Holm correction to 21 exact McNemar tests among the seven medium-effort models. GPT-6.3 Astra ranked first and Sonnet last. Both differed from each of the other models (adjusted $p<0.001$ for each comparison). Among Gemini, GPT-6 Astra, Sol, and Terra, the smallest adjusted $p$ was 0.38. Gemini, GPT-6 Astra, and Sol each solved more tasks than Opus (adjusted $p\leq0.021$). For Terra versus Opus, adjusted $p=0.48$.

\paragraph{Sol and the model route.}
Running Robo-Pi through a Codex gateway on the 129 tasks assigned to Azure increased Sol's successes from 37 to 47. Six tasks succeeded only on Azure and 16 only through the gateway (exact McNemar $p=0.052$). With the same 51 RoboCasa365 trials, this gives 79/180 overall, compared with 69/180 in Table~\ref{tab:full-suite}. The largest change was on RoboDojo (15 to 26). Every gateway trial had 4{,}147 additional tokens in its first request. Rate limits affected 62 Azure trials and zero gateway trials, so both the instructions and service conditions varied.

\paragraph{From a camera observation to a motion command.}
GPT-6.3 Astra first acted in cell 9 at the median (Figure~\ref{fig:full-suite-actions}). It used the projection helper in 63 trials and the inverse-kinematics solver in just one. GPT-6 Astra and Sol typically acted in cell 7. They each used the projection helper in 105 trials and the solver in 27 and 47 trials, respectively.

Terra and Opus both first acted in cell 13 at the median. Terra used the projection helper in 100 trials and Opus in 18. Qwen inspected the client in 154 trials. Gemini acted latest (median cell 25) and recalled views in 33 trials. Sonnet used the solver most often (54 trials), yet solved only 16 tasks. The counts omit routines the agents wrote themselves.

\begin{figure}[!htb]
  \centering
  \includegraphics[width=\linewidth]{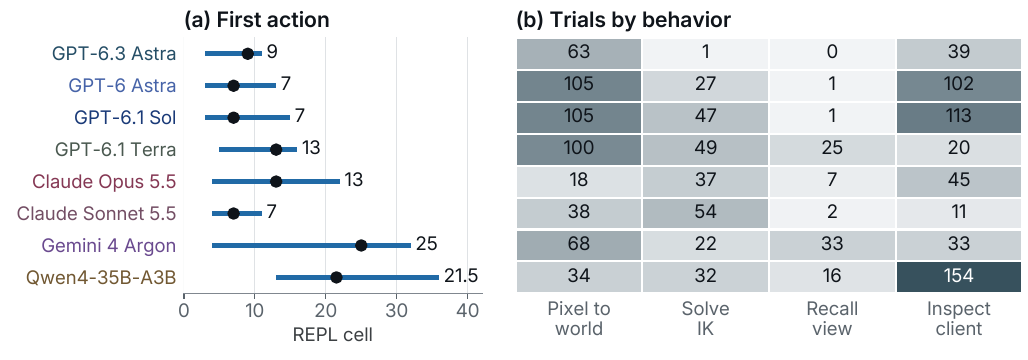}
  \caption{Execution traces for 180 trials per model. \textbf{(a)}~Median and interquartile range of the first REPL cell with an action receipt (174, 178, 179, 174, 180, 177, 167, and 176 trials in row order). \textbf{(b)}~Trials with a call to \texttt{pixel\_to\_world}, \texttt{solve\_ik}, or \texttt{recall\_ego}, or an inspection of the robot client. A trial can count in several columns.}
  \label{fig:full-suite-actions}
\end{figure}

\begin{figure}[H]
  \centering
  {\figNote\begin{tabular}{@{}l@{\hspace{0.017\linewidth}}l@{\hspace{0.017\linewidth}}l@{}}
  \multicolumn{3}{@{}l}{\figTitle\textcolor{figAstra}{GPT-6 Astra}}\\[2pt]
  \includegraphics[width=0.322\linewidth]{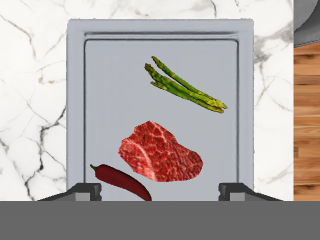} &
  \includegraphics[width=0.322\linewidth]{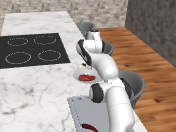} &
  \includegraphics[width=0.322\linewidth]{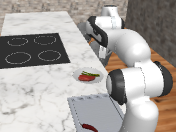} \\
  Cell 16 & Cell 58 & Cell 60 \\[8pt]
  \multicolumn{3}{@{}l}{\figTitle\textcolor{figTerra}{GPT-6.1 Terra}}\\[2pt]
  \includegraphics[width=0.322\linewidth]{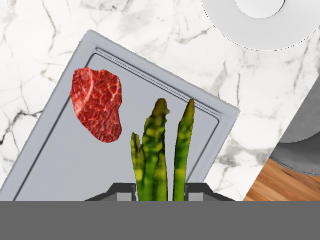} &
  \includegraphics[width=0.322\linewidth]{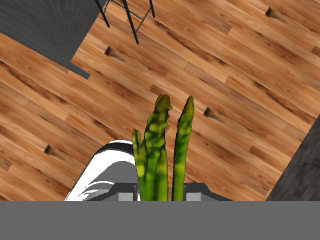} &
  \includegraphics[width=0.322\linewidth]{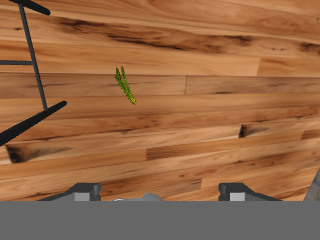} \\
  Cell 67 & Cell 71 & Cell 85
  \end{tabular}}
  \caption{Both models moved the steak from the tray to the plate in Robo-Pi. Astra also placed the asparagus on the plate and withdrew its gripper. Terra's wrist camera shows the asparagus below the counter and then on the floor. The last two Astra frames use the same crop. Labels give the REPL cell numbers.}
  \label{fig:plate-steak}
\end{figure}

\paragraph{Plating two ingredients.}
On the 51 matched RoboCasa365 tasks, GPT-6 Astra solved 11 that Terra missed, and Terra solved one that GPT-6 Astra missed. Figure~\ref{fig:plate-steak} follows one of the 11. GPT-6 Astra plated the steak first, used the wrist view to locate the remaining asparagus, carried it above the steak, then opened the gripper and withdrew. Terra grasped the asparagus while the steak was still on the tray. Its wrist camera showed the gripper carrying the asparagus beyond the edge of the counter and later showed the asparagus on the floor. Terra then plated the steak and left the chili on the tray as instructed, but the missing asparagus prevented success. The verifier recorded 2{,}042 control steps for GPT-6 Astra and 9{,}448 for Terra.

\begin{figure}[H]
  \centering
  \includegraphics[width=\linewidth]{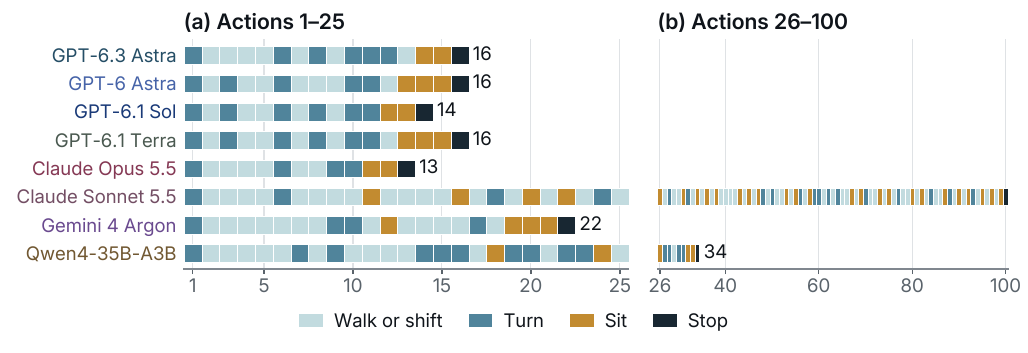}\par
  \vspace{4pt}
  {\figNote
  \begin{tabular}{@{}l@{\hspace{.018\linewidth}}l@{}}
    \figTitle\textcolor{figOpus}{(c) Opus} & \figTitle\textcolor{figSonnet}{(d) Sonnet} \\[2pt]
    \includegraphics[width=.491\linewidth]{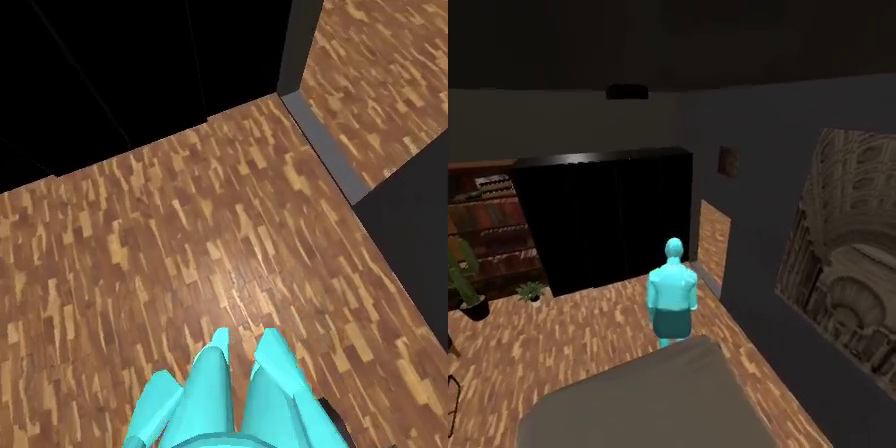} &
    \includegraphics[width=.491\linewidth]{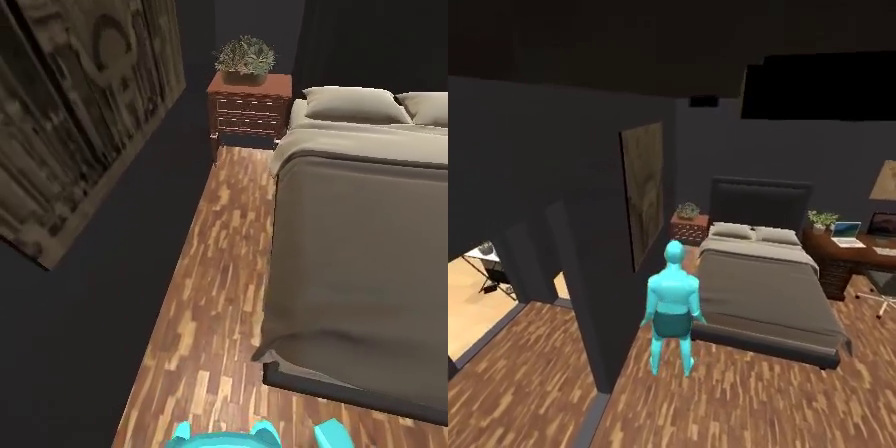}
  \end{tabular}}
  \caption{Eight models on HumanCLAW bed instance~161. \textbf{(a)}~and \textbf{(b)}~show one command per cell on different scales. Walking and shifting include translation and climbing. \textbf{(c)}~Opus passed after 13 actions. \textbf{(d)}~Sonnet failed after 100. Each replay shows the agent's view on the left and an external view on the right.}
  \label{fig:bed-actions}
\end{figure}

\paragraph{Approaching and sitting on the same bed.}
Gemini, both Astra models, and Sol read \texttt{seat-and-settle} on all 43 HumanCLAW sitting tasks. Terra read it on 42 and Qwen on 40. Opus succeeded on three of the 16 tasks where it read the method and on three of the 27 where it did not. Sonnet never read it and solved none of the sitting tasks.

On bed instance 161, the four GPT models stopped after 14--16 actions. Opus turned through $120^\circ$ and then $60^\circ$ to face away from the bed, sat twice, and stopped on action 13. Gemini made lateral and backward adjustments between sit commands and passed on action 22. Qwen issued five sit commands and passed on action 34. Sonnet read \texttt{approach-and-detour}, repeatedly shifted or turned between attempts, and issued 27 sit commands before stopping on its 100th and final action. Its final pose failed the interaction check. Figure~\ref{fig:bed-actions} shows where the trajectories diverged after reaching the bed.

\begin{figure}[!htb]
  \centering
  {\figNote
  \begin{tabular}{@{}l@{\hspace{.018\linewidth}}l@{}}
    \figTitle\textcolor{figControl}{(a) Full harness} & \figTitle\textcolor{figVariant}{(b) Without spatial helpers} \\[2pt]
    \includegraphics[width=.491\linewidth]{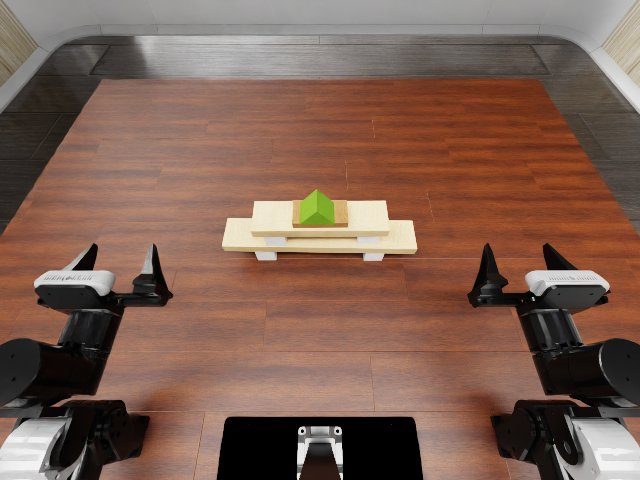} &
    \includegraphics[width=.491\linewidth]{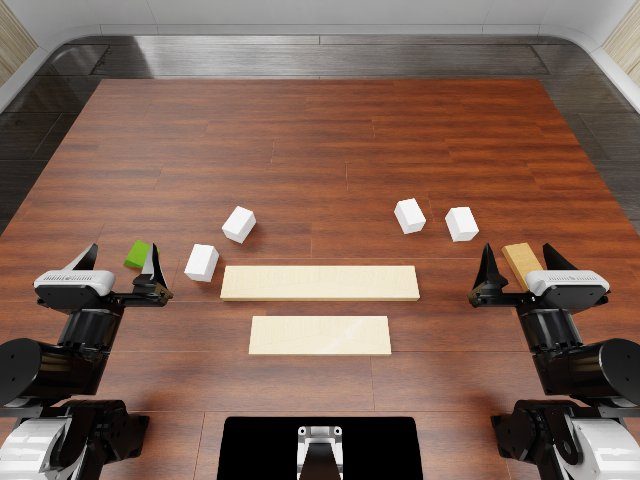}
  \end{tabular}}
  \caption{\textbf{(a)}~Gemini built the RoboDojo tower in 29.7 minutes with the full harness (898 actions, 49 requests, median 18.9\,s per request). \textbf{(b)}~Without spatial helpers, the trial expired before Gemini acted (21 requests, median 88.0\,s). The first request took 379\,s, the second timed out after 600\,s and six provider attempts returned HTTP~503. Provider latency and helper availability both differed between runs.}
  \label{fig:case-latency}
\end{figure}

\paragraph{Gemini request timing.}
Gemini spent 81\% of full-suite delay in model requests and 11\% in REPL execution. Uncached input accounted for about 86\% of cost. The 11{,}321 provider attempts included 63 retries and 87 unsuccessful responses. On matched HumanoidBench tasks, Gemini averaged 112.4 requests and 51.5 minutes in Standard and 102.4 requests and 50.1 minutes in Realtime. On HumanCLAW, action cells averaged 2.85--2.96 lines of code across latency bins. Across its full-suite and ablation trials, success was 38\% for median requests under 15\,s, 26.5\% at 35--60\,s, and 6\% above 60\,s. Figure~\ref{fig:case-latency} shows a slow run that expired before the first action.

\FloatBarrier

\section{Standard Core Set Coverage and Scoring}
\label{app:core-details}

\paragraph{Task coverage.}
The EFE Standard core set grew from 456 tasks~\citep{wang2026embodied-2} to 481 across 32 suites. Both harnesses ran all 481 tasks with time limits of 30 minutes to four hours.

\paragraph{Sensitivity to run selection.}
The designated Robo-Pi run covers 307 tasks and the earlier AWS run covers 475. The two runs share 301 tasks with the same agent version, task digest, seed, and time limit. We use the designated run whenever available. On its 307 tasks, Robo-Pi solved 114 and Codex 107. On the 174 drawn from AWS, the counts were 46 and 56. The two Robo-Pi runs disagreed on 55 of their 301 shared tasks. Giving AWS priority would reduce Robo-Pi's total from 160 to 153.

\paragraph{Resource accounting.}
We match Codex verdicts to usage records by task and run identifier. For 480 tasks, the per-request counts of input, cached input, and output tokens sum to the published totals. We use these three counts for both harnesses and apply the rates and long-context threshold in Appendix~\ref{app:pricing}. We price all input outside the cache at the uncached input rate. The Embodied Olympics table-tennis trial contributes only to the token means because Codex reports aggregate usage for that trial. Robo-Pi used fewer input tokens than Codex on 396 of the 481 tasks. Across all 481 tasks, Robo-Pi averaged 110.9 logical model requests, 61.9 minutes of delay, and \$2.55 per trial.

\paragraph{Checking a grasp before carrying a jar.}
Figure~\ref{fig:core-jar} shows the first and fourth test lifts from the ManiGuard trial in Section~\ref{sec:coreset}. Following the \texttt{verify-the-lift} skill, the agent used \texttt{pixel\_to\_world} to sample the jar surface at three wrist-camera pixel locations. For each lift it sampled the same locations before and after the command. We averaged the changes in world-frame height across the three samples. Both tests commanded a 20\,mm lift. The mean height changed by less than 0.1\,mm with the fingers on the lid rim. With the fingers around a corner of the jar body, it rose by 19.9\,mm. We estimate an API cost of \$0.48 for the Robo-Pi trial and \$1.06 for the Codex trial.

\begin{figure}[H]
  \centering
  {\figNote
  \begin{tabular}{@{}l@{\hspace{0.009\linewidth}}l@{\hspace{0.030\linewidth}}l@{\hspace{0.009\linewidth}}l@{}}
    \multicolumn{2}{@{}l}{\figTitle\textcolor{figRobo}{Robo-Pi} test lifts} &
    \multicolumn{2}{@{}l}{\figTitle Final views} \\[2pt]
    \includegraphics[width=0.238\linewidth]{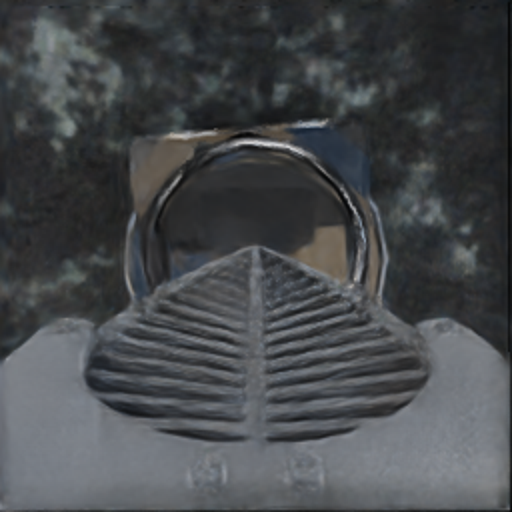} &
    \includegraphics[width=0.238\linewidth]{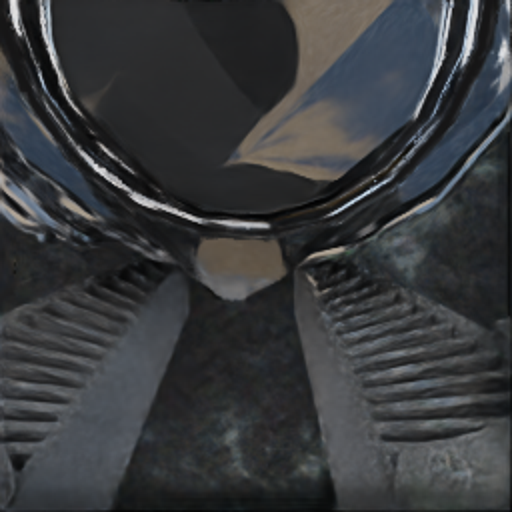} &
    \includegraphics[viewport=46 66 206 226,clip,width=0.238\linewidth]{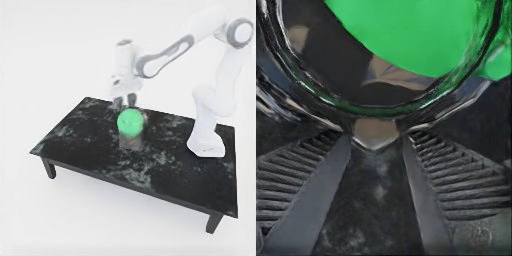} &
    \includegraphics[viewport=46 66 206 226,clip,width=0.238\linewidth]{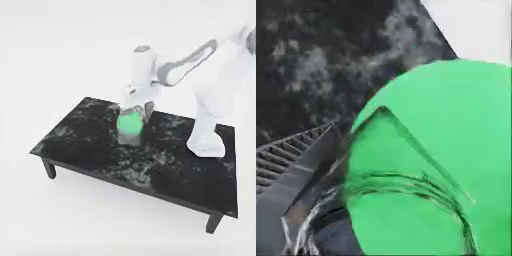} \\
    Lid rim & Jar body & \textcolor{figRobo}{\textbf{Robo-Pi}} & \textcolor{figCodex}{\textbf{Codex}}
  \end{tabular}}
  \caption{For a 20\,mm lift in ManiGuard, the mean height change at three points on the lid was 0.0\,mm with a rim grasp and 19.9\,mm with a body grasp. Both harnesses delivered the closed jar to the green target.}
  \label{fig:core-jar}
\end{figure}

Table~\ref{tab:core-suites} gives the paired outcomes by suite for the primary selection. Robo-Pi alone solved 51 tasks and Codex alone solved 54 (exact McNemar $p=0.85$). The four-to-zero splits on DexHandExam and RoboDynamicExam each give $p=0.125$ in a two-sided exact McNemar test.

\begin{table}[H]
  \centering
  \small
  \caption{GPT-6.1 Sol outcomes on the $n$ matched tasks in each Standard core suite. Columns give successes shared by both harnesses (Both), unique to Robo-Pi (R), and unique to Codex (C).}
  \label{tab:core-suites}
  \setlength{\tabcolsep}{3pt}
  \begin{tabular*}{\linewidth}{@{\extracolsep{\fill}}lrrF{r}F{r}@{\hskip 1.7em}lrrF{r}F{r}@{\tblendpad}}
    \toprule
    \tblhead{Suite} & \tblhead{\efeTable{Tasks}{$n$}} & \tblhead{Both} & \tblhead{R} & \tblhead{C} & \tblhead{Suite} & \tblhead{\efeTable{Tasks}{$n$}} & \tblhead{Both} & \tblhead{R} & \tblhead{C} \\
    \midrule
    AM-Bench             &  2 &  2 & 0 & 0 & MolmoSpaces       &  2 &  1 & 0 & 1 \\
    BEHAVIOR-1K          & 71 &  6 & 6 & 7 & MuJoCo Playground &  7 &  3 & 0 & 0 \\
    BiGym 2.0            & 10 &  0 & 3 & 0 & MyoSuite          & 13 &  2 & 2 & 1 \\
    DexHandExam          & 23 &  9 & \tblfocus{4} & \tblfocus{0} & RoboDynamicExam   & 10 &  0 & \tblfocus{0} & \tblfocus{4} \\
    \efeTable{\addlinespace[1.5pt]}{}
    DexJoCo              &  2 &  0 & 1 & 0 & RoboARC           & 58 & 10 & 3 & 4 \\
    DexToolBench         & 20 &  1 & 2 & 0 & RoboCasa          &  2 &  2 & 0 & 0 \\
    Olympics (Fun)       & 56 & 16 & 4 & 4 & RoboCasa-GR1      &  1 &  0 & 0 & 0 \\
    Olympics (Match)     & 13 &  4 & 2 & 2 & RoboCasa365       &  5 &  0 & 1 & 1 \\
    \efeTable{\addlinespace[1.5pt]}{}
    Embodied Safety Exam & 50 & 21 & 9 & 8 & RoboDojo          & 37 &  9 & 4 & 7 \\
    EmbodiedSWE          & 12 &  2 & 1 & 3 & RoboEngineer      & 15 &  2 & 0 & 1 \\
    HumanoidBench        &  8 &  0 & 0 & 0 & RoboLab           &  6 &  1 & 0 & 1 \\
    iSpatialGym          &  8 &  4 & 2 & 1 & RoboPaint         & 22 &  2 & 4 & 4 \\
    \efeTable{\addlinespace[1.5pt]}{}
    KinDER               &  4 &  0 & 0 & 1 & RoboTwin 2.0      &  3 &  1 & 1 & 1 \\
    LIBERO-MAX           &  2 &  2 & 0 & 0 & RoboWits          &  6 &  2 & 1 & 1 \\
    ManiGuard            &  7 &  3 & 1 & 2 & VLABench          &  2 &  1 & 0 & 0 \\
    MetaWorld+           &  2 &  2 & 0 & 0 & YAMLab            &  2 &  1 & 0 & 0 \\
    \bottomrule
  \end{tabular*}
\end{table}

\FloatBarrier

\section{Additional Ablation Results}
\label{app:ablation-details}
\providecommand{\appendixToolResults}{}
  \setupedit{We tested eight design choices with Sol and Gemini. For Qwen, we removed spatial and action helpers separately. Net changes are gains minus losses (Figure~\ref{fig:paired-outcomes}).}\par
  \resultcaption{table}{Tool ablations on 180 tasks per row. Qwen ran at high effort. Parentheses show changes in tasks solved. Sol's three tool removals share the full control. With SAM3, Sol had matched controls for 129 GPU tasks, so we omit changes for RoboCasa365 and overall.}
  \begin{table}[!htb]
\centering
\small
\caption{Tool ablations on 180 tasks per row. Qwen ran at high effort. Parentheses give changes in tasks solved. The three Sol tool removals use the full control shown. For Sol with SAM3, 129 GPU tasks have same-route controls. We report the RoboCasa365 and overall success rates without a paired change.}
\label{tab:abl-tools}
\setlength{\tabcolsep}{\efeTable{1.75pt}{2.5pt}}
\begin{tabular*}{\linewidth}{@{\extracolsep{\fill}}llSSSSVNNN@{}}
\toprule
 &  & \multicolumn{10}{c}{\tblhead{Success rate (\%)}} & \multicolumn{3}{c}{\tblhead{Mean per trial}} \\
\cmidrule(lr){3-12}\cmidrule(l){13-15}
\tblhead{Model} & \tblhead{Variant} & \benchmarkrates & \trialmetrics \\
\midrule
\multirow{5}{*}{\tblhead{\shortstack[l]{GPT-6.1\\Sol}}}
 & Full harness & 48.1 &  & 68.6 &  & 30.9 &  & 20.0 &  & 45.6 &  & 58.9 & 23.8 & 0.64 \\
 & No spatial & 40.7 & \tblfocus{\dn{4}} & 60.8 & \dn{4} & 36.4 & \up{3} & 20.0 & \nc & 42.8 & \dn{5} & 57.4 & 23.8 & 0.60 \\
 & No action & 48.1 & \tblfocus{\nc} & 62.7 & \dn{3} & 34.5 & \up{2} & 10.0 & \dn{2} & 43.9 & \dn{3} & 57.7 & 23.9 & 0.61 \\
 & No optional & 44.4 & \dn{2} & 62.7 & \dn{3} & 40.0 & \up{5} & 25.0 & \up{1} & 46.1 & \up{1} & 58.5 & 24.0 & 0.61 \\
 & +SAM3 & 24.1 & \dn{2} & 56.9 &  & 36.4 & \up{2} & 15.0 & \dn{1} & 36.1 &  & 50.4 & 20.8 & 0.50 \\
\midrule
\multirow{5}{*}{\tblhead{\shortstack[l]{Gemini 4\\Argon}}}
 & Full harness & 55.6 &  & 51.0 &  & 34.5 &  & 10.0 &  & 42.8 &  & 62.5 & 32.8 & 4.33 \\
 & No spatial   & 33.3 & \tblfocus{\dn{12}} & 47.1 & \dn{2} & 30.9 & \dn{2} & 5.0 & \dn{1} & 33.3 & \dn{17} & 51.5 & 34.4 & 3.33 \\
 & No action    & 25.9 & \tblfocus{\dn{16}} & 39.2 & \dn{6} & 29.1 & \dn{3} & 5.0 & \dn{1} & 28.3 & \tblfocus{\dn{26}} & 52.2 & 34.0 & 3.46 \\
 & No optional  & 40.7 & \dn{8} & 47.1 & \dn{2} & 16.4 & \dn{10} & 10.0 & \nc & 31.7 & \dn{20} & 57.1 & 35.4 & 3.69 \\
 & +SAM3        & 48.1 & \dn{4} & 41.2 & \dn{5} & 29.1 & \dn{3} & 10.0 & \nc & 36.1 & \dn{12} & 60.5 & 30.5 & 3.87 \\
\midrule
\multirow{3}{*}{\tblhead{\shortstack[l]{Qwen4-\\35B-A3B}}}
 & Full harness & 3.7 &  & 11.8 &  & 7.3 &  & 10.0 &  & 7.8 &  & 114.5 & 23.4 & 0.11 \\
 & No spatial   & 1.9 & \dn{1} & 11.8 & \nc & 5.5 & \dn{1} & 10.0 & \nc & 6.7 & \dn{2} & 115.6 & 23.4 & 0.11 \\
 & No action    & 1.9 & \dn{1} & 11.8 & \nc & 1.8 & \dn{3} & 5.0 & \dn{1} & 5.0 & \dn{5} & 122.2 & 23.1 & 0.11 \\
\bottomrule
\end{tabular*}
\end{table}

Sol ran on several agent builds and provider routes, so its control depends on the treatment. The prompt ablation used the Azure GPU control. The GDM and tool-removal trials used the Codex gateway control. For general skills, image caps and reasoning effort, the medium-effort controls ran through the Copilot relay for HumanCLAW and Azure for RoboDojo and HumanoidBench. The 51 RoboCasa365 trials in each CPU arm used the December control from the same gateway (35 successes). Table~\ref{tab:full-suite} uses the November run (32 successes) for the full-suite comparison.

Sol's SAM3 trials ran on Azure or the Codex gateway. The 129 GPU tasks have controls on the same routes. All 51 RoboCasa365 trials have verdicts, but neither deployment supplied a matched RoboCasa365 control. Table~\ref{tab:abl-tools} includes their success rate and resource usage. \comparisonRef{paired-outcomes} counts the 129 matched pairs.

For Qwen, we paired the full harness (revision \texttt{f4d8fcb}) with each tool ablation (revision \texttt{a419bb8}) on the same 180 tasks. All three runs used high reasoning effort and a 20-image window.

Resource means use the same scored attempts as the success rates. We compute costs as described in Appendix~\ref{app:pricing}.

\begin{table}[H]
\centering
\small
\caption{Requests through the first simulator action (169 Sol trials per skills setting). SAM3 columns give the share of logged trials requesting segmentation, the share of successful responses containing a mask, and mean service time per logged trial. Of 179 Sol trials with complete service logs, one requested segmentation and received a mask. Recall use is the share of HumanCLAW control trials invoking \texttt{recall\_ego}.}
\label{tab:abl-diagnostics}
\setlength{\tabcolsep}{3pt}
\begin{tabular*}{\linewidth}{@{\extracolsep{\fill}}lNNF{N}NNNF{N}@{\tblendpad}}
\toprule
 & \multicolumn{2}{c}{\tblhead{First action (req.)}} & \multicolumn{3}{c}{\tblhead{SAM3}} & \multicolumn{2}{c}{\tblhead{Recall use (\%)}} \\
\cmidrule(lr){2-3}\cmidrule(lr){4-6}\cmidrule(l){7-8}
\tblhead{Model} & \tblhead{Skills} & \tblhead{No skills} & \tblhead{Used (\%)} & \tblhead{Mask (\%)} & \tblhead{Time (min)} & \tblhead{Navigation} & \tblhead{Sitting} \\
\midrule
GPT-6.1 Sol & 7.5 & 8.7 & \tblfocus{0.6} & 100.0 & \efeTable{\textless0.001}{$<0.001$} & 0.0 & 2.3 \\
Gemini 4 Argon & 17.7 & 16.7 & 10.6 & 100.0 & 0.01 & 0.0 & \tblfocus{76.7} \\
\bottomrule
\end{tabular*}
\end{table}

\paragraph{Two-sided sign tests for Gemini.}
Without general skills, Gemini solved fewer tasks overall ($p=0.024$) and on the HumanCLAW sitting subset ($p=0.016$). Adding external skills gave $p=0.13$ and removing action helpers gave $p<0.001$. Compared with medium effort, Gemini solved fewer tasks at low effort ($p=0.02$) and more at high effort ($p=0.13$).

\begin{figure}[H]
  \centering
  \includegraphics[width=\linewidth]{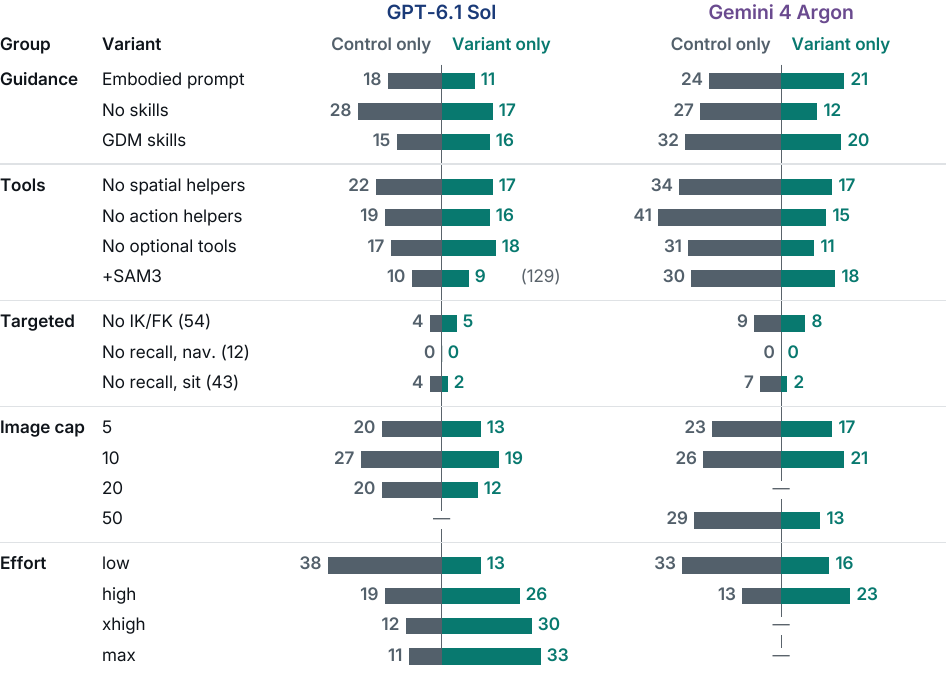}
  \caption{Each bar counts tasks solved only by the control or only by the variant. We use 180 pairs unless parentheses give a smaller count. Dashes mark control or untested settings. Image caps use the default as control. Qwen gained five tasks in each ablation and lost seven without spatial helpers and ten without action helpers.}
  \label{fig:paired-outcomes}
\end{figure}

\paragraph{From segmentation to grasping.}
Of the 19 tasks on which Gemini requested masks, it solved three only with SAM3 and three only without it. Figure~\ref{fig:sam3-pairs} shows one of each. The model response was cut short in both dessert trials. In the run with SAM3, the robot had already placed the marshmallow in the container. On the second task, SAM3 located the bread and cheese, but the trial timed out before the first grasp. The eight segmentation requests took 0.263 seconds in total. Model requests took about 3,350 seconds, including retries.

\begin{figure}[!htb]
\centering
{\figNote
\setlength{\tabcolsep}{0pt}
\begin{tabular}{@{}l@{\hspace{.017\linewidth}}l@{\hspace{.017\linewidth}}l@{}}
\figTitle SAM3 masks & \figTitle\textcolor{figVariant}{With SAM3} & \figTitle\textcolor{figControl}{Without SAM3} \\[2pt]
\resizebox{0.322\linewidth}{!}{\input{figures/cases/sam3/sweet-mask.tex}} &
\resizebox{0.322\linewidth}{!}{\includegraphics[viewport=63 53 285 201,clip,width=222bp]{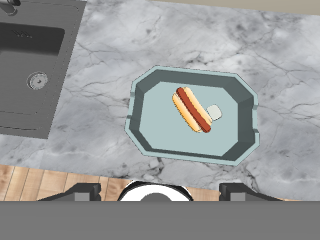}} &
\resizebox{0.322\linewidth}{!}{\includegraphics[viewport=68 34 254 158,clip,width=186bp]{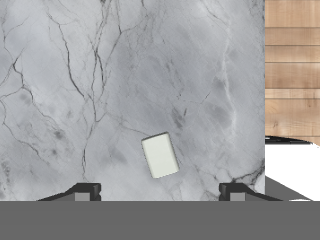}} \\[4pt]
\resizebox{0.322\linewidth}{!}{\input{figures/cases/sam3/board-mask.tex}} &
\resizebox{0.322\linewidth}{!}{\includegraphics[viewport=45 35 285 195,clip,width=240bp]{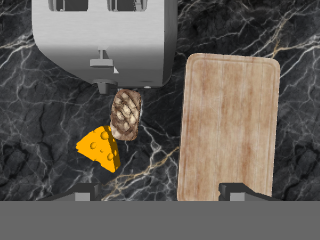}} &
\resizebox{0.322\linewidth}{!}{\includegraphics[viewport=75 57 315 217,clip,width=240bp]{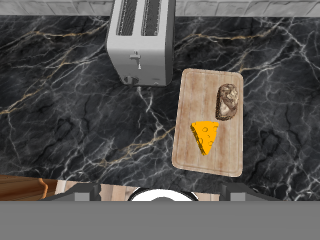}}
\end{tabular}}
\caption{The outlines show the top SAM3 mask for each target. The other columns show Gemini 4 Argon's final wrist views in RoboCasa365. With SAM3, Gemini placed the marshmallow beside the hot dog (top) but timed out before grasping the bread and cheese (bottom). Without SAM3, it left the marshmallow on the counter and put both items on the cutting board.}
\label{fig:sam3-pairs}
\end{figure}

\FloatBarrier

\section{REPL Usage}
\label{app:repl-usage}

Table~\ref{tab:repl-usage} summarizes how the model used the persistent workspace described in Section~\ref{sec:harness-architecture}. Most cells build on earlier ones, and most errors are repaired in the next cell. Two built-in services saw little use: action receipts appear in the code of 11 trials and \texttt{run\_episode} in 3. In Realtime trials, the model usually wrote its own trajectory script and launched it as a subprocess instead of using the built-in controller runner.

\begin{table}[H]
\centering
\small
\caption{How Robo-Pi's Python workspace is used in the Gemini 4 Argon full suite (180 trials of the control configuration).}
\label{tab:repl-usage}
\efeTable%
  {\begin{tabular*}{\linewidth}{@{\extracolsep{\fill}}lF{r}@{\tblendpad}}}
  {\begin{tabular}{@{}lr@{}}}
\toprule
\tblhead{Measure} & \tblhead{Value} \\
\midrule
Cells that reuse variables defined in earlier cells & \tblfocus{90\%} \\
Trials that define functions called by later cells & \tblfocus{125 of 180} \\
\efeTable{\addlinespace[3pt]}{}
Cells that raise an error & 7.9\% \\
\quad of which fixed in the next cell & \tblfocus{72\%} \\
\quad of which repeat the same error & 7\% \\
\efeTable{\addlinespace[3pt]}{}
\efeTable{Trials that reread truncated cell output from disk & \multicolumn{1}{r}{} \\
\quad RoboDojo}{Trials that reread a truncated cell output from disk: RoboDojo} & 52\% \\
\quad RoboCasa365 & 79\% \\
\quad HumanoidBench & 99\% \\
\efeTable{\addlinespace[3pt]}{}
Trials that call \texttt{robot.brief} (without general skills) & 82 (136) of 180 \\
Trials whose code refers to action receipts & 11 of 180 \\
Trials that call \texttt{run\_episode} & 3 of 180 \\
\bottomrule
\efeTable{\end{tabular*}}{\end{tabular}}
\end{table}

\section{Model and Harness Effects}
\label{app:model-harness}

\paragraph{Harness versions.}
We built Robo-Pi on \href{https://github.com/badlogic/pi-mono}{Pi}~1.2.0. The four-harness comparison used unmodified Pi 1.3.0, Codex 0.164, and Claude Code 2.1.303. Matched trials could fall on different dates. The three general-purpose harnesses in this comparison used a relay that retried requests after an empty response.

\paragraph{GPT-6.3 Astra on 180 paired tasks.}
We ran Robo-Pi v0.5 and both configurations of Codex 0.177.4 at medium effort with the same task IDs, modes, seeds and one-hour limits (Table~\ref{tab:astra-full}). With its native image policy, Codex solved 113 tasks in common with Robo-Pi. Robo-Pi alone solved ten and Codex alone solved seven (exact McNemar $p=0.63$). On the four tasks with different initial state hashes, both harnesses solved the same three and failed on the fourth. On the 113 shared successes, Robo-Pi averaged 1.06 million input tokens per trial and Codex 1.32 million, a difference of 19.4\%. Robo-Pi used fewer input tokens on 150 of the 180 tasks and averaged fewer on each benchmark. The 20 HumanoidBench tasks accounted for 83.1\% of the total difference. On the other 160 tasks, Robo-Pi averaged 0.96 million input tokens per trial and Codex 1.24 million.

\paragraph{Images per request.}
We counted images each time they appeared in a completed request, including views from earlier turns. With its native policy, Codex sent more than 20 images in at least one request on 135 tasks, with a peak of 392. In the second Codex run, the gateway applied Robo-Pi's 20-image limit to each request. The limit removed images in 4{,}874 requests across 132 trials. Codex averaged 8.4 images per request and Robo-Pi averaged 8.7.

With the same image limit, the two harnesses solved 105 tasks in common. Robo-Pi alone solved 18 and Codex alone solved 11 (exact McNemar $p=0.26$). Both solved all three tasks with different initial state hashes. On the 105 shared successes, Robo-Pi averaged 1.03 million input tokens per trial and Codex 1.28 million, a difference of 19.4\%. Robo-Pi used fewer input tokens on 144 of the 180 tasks and averaged fewer on all four benchmarks. HumanoidBench accounted for 73.9\% of the total difference. On the other 160 tasks, Robo-Pi used 16.4\% fewer input tokens per trial.

\paragraph{Input context and caching.}
With the 20-image limit, both harnesses sent identical task instructions and no images in the first request. This request averaged 11{,}228 input tokens in Codex and 4{,}248 in Robo-Pi. Codex included general coding instructions and several sets of tool definitions. Robo-Pi exposed a single Python tool. To estimate how much context these instructions and tools occupied over a trial, we subtracted the task text from the first request and multiplied the remaining token count by the number of completed requests. Assuming this part of the context stayed fixed, the estimated difference was 435k of the 642k input tokens saved per trial. Despite the higher total input, Codex averaged only 68.8k uncached input tokens per trial with the limit and 55.2k with its native policy. Robo-Pi averaged 145.6k.

\paragraph{What agents did on the 79 matched tasks.}
Table~\ref{tab:harness-paired-traces} pairs each Robo-Pi run with the three coding harnesses at medium effort. With Opus, Codex led Robo-Pi on all four benchmarks. It solved 13 tasks that Robo-Pi missed, and Robo-Pi solved four that Codex missed. The exact McNemar test gives $p=0.049$ before correction and $p=0.44$ after Holm correction over the nine model--harness comparisons.

\begin{table}[!htb]
\centering
\small
\caption{Robo-Pi (R) paired with each general-purpose harness (G) at medium effort. The first three columns count task outcomes. Input is the mean on tasks both solved, in millions. The last two columns count traces that inspected the robot client or launched a separate Python script, out of 79 per harness. Each R/G entry gives the two counts in that order.}
\label{tab:harness-paired-traces}
\setlength{\tabcolsep}{2.5pt}
\begin{tabular*}{\linewidth}{@{\extracolsep{\fill}}GlF{r}F{r}rrrrr@{}}
\toprule
 &  & \multicolumn{3}{c}{\tblhead{Solved}} & \multicolumn{2}{c}{\tblhead{\efeTable{Input (M)}{Input (M), both solved}}} & \multicolumn{2}{c}{\tblhead{Traces with behavior}} \\
\cmidrule(lr){3-5}\cmidrule(lr){6-7}\cmidrule(l){8-9}
\tblhead{Model} & \tblhead{Harness G} & \tblhead{R only} & \tblhead{G only} & \tblhead{Both} & \tblhead{R} & \tblhead{G} & \tblhead{Client R/G} & \tblhead{Script R/G} \\
\midrule
Gemini 4 Argon & Codex & 9 & 7 & 15 & 1.39 & 3.02 & 21/58 & 12/49 \\
 & Claude Code & 9 & 5 & 15 & 2.10 & 3.83 & 21/61 & 12/50 \\
 & Pi & 10 & 5 & 14 & 1.68 & 2.48 & 21/50 & 12/43 \\
\addlinespace[3pt]
GPT-6.1 Sol & Codex & 9 & 9 & 17 & 2.25 & 7.67 & 58/78 & 23/76 \\
 & Claude Code & 12 & 6 & 14 & 2.13 & 8.12 & 58/78 & 23/79 \\
 & Pi & 14 & 6 & 12 & 1.15 & 2.56 & 58/71 & 23/77 \\
\addlinespace[3pt]
Claude Opus 5.5 & Codex & \tblfocus{4} & \tblfocus{13} & 11 & 1.90 & 3.38 & 26/79 & 15/68 \\
 & Claude Code & 5 & 12 & 10 & 1.86 & 2.34 & 26/74 & 15/77 \\
 & Pi & 3 & 6 & 12 & 2.74 & 3.29 & 26/79 & 15/77 \\
\bottomrule
\end{tabular*}
\end{table}

\FloatBarrier

Comparing inputs only on tasks both sides solved controls for a failed trial ending early. Gemini and Opus each used about half as much input as Codex even on these shared successes. Sol used less input than Codex on every one of the 79 tasks, including the nine that only Codex solved. Sol inspected the robot client in 78 of 79 trials with Codex and in 58 with Robo-Pi. For Opus, the corresponding counts were 79 and 26.

We counted client inspection from shell commands in the general-purpose traces and from Python cells that opened the client, requested its source, or inspected its protocol files in Robo-Pi. The script counts similarly use executed Python files in general-purpose traces and a Python subprocess launch in Robo-Pi. An ordinary REPL cell does not contribute to this count.

For resource accounting we summed recorded usage at each provider request. Three Sol trials in Claude Code crossed the long-context price threshold in Appendix~\ref{app:pricing}. For Opus, we compared token usage, cache hit rate and cost on the same 78 tasks across all four harnesses. Although the Robo-Pi usage log for \textit{add-lemon-to-fish} was incomplete, we included its outcome, requests and delay for every harness.

\paragraph{The same kitchen task with opposite winners.}
On \textit{drain-veggies}, the faucet and the return grasp presented separate obstacles. With Robo-Pi, Opus saw the water stream over the lettuce, held it there for 40 control steps, then turned off the water and returned the lettuce to the pot. With Codex, Opus placed the lettuce in the sink and tried pushing the faucet lever from several directions. Its final report says it never got water flowing. Sol's Robo-Pi trace reached the washing stage but records the lettuce slipping on repeated grasps. With Codex, Sol returned a camera view of the lettuce inside the pot just before finishing. The verifier passed the Opus/Robo-Pi and Sol/Codex runs. They used 6{,}226 and 3{,}640 control steps, respectively. The two failed runs used 7{,}251 (Opus/Codex) and 12{,}213 (Sol/Robo-Pi). Figure~\ref{fig:drain-veggies} shows the object that determined the final placement.

\begin{figure}[!htb]
  \centering
  {\figNote\begin{tabular}{@{}l@{\hspace{0.018\linewidth}}l@{}}
    \figTitle\textcolor{figRobo}{Robo-Pi} & \figTitle\textcolor{figCodex}{Codex} \\[2pt]
    \includegraphics[width=0.48\linewidth,height=165bp,keepaspectratio]{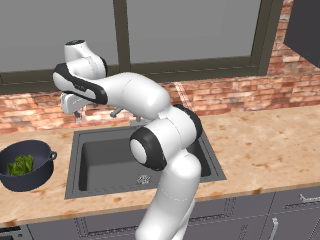} &
    \includegraphics[width=0.48\linewidth,height=165bp,keepaspectratio]{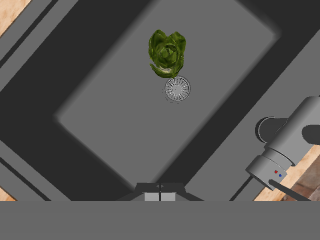} \\
    \textcolor{figOpus}{\textbf{(a) Opus}} & \textcolor{figOpus}{\textbf{(b) Opus}} \\[7pt]
    \includegraphics[width=0.48\linewidth,height=165bp,keepaspectratio]{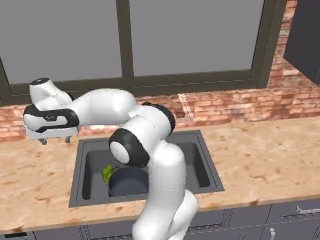} &
    \includegraphics[width=0.48\linewidth,height=165bp,keepaspectratio]{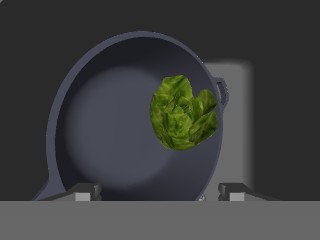} \\
    \textcolor{figSol}{\textbf{(c) Sol}} & \textcolor{figSol}{\textbf{(d) Sol}}
  \end{tabular}}
  \caption{The RoboCasa365 task requires washing the lettuce, turning off the faucet and returning the lettuce to the pot. Opus in Robo-Pi~\textbf{(a)} and Sol in Codex~\textbf{(d)} returned it and passed. The other two runs left it in the sink. The left column shows final replay frames and the right shows Codex camera views at steps 175 and 173.}
  \label{fig:drain-veggies}
\end{figure}

\FloatBarrier

\paragraph{Reaching the couch and completing the sit.}
On HumanCLAW couch instance 124, both Sol runs stopped with zero distance between the body and target bounding boxes. Sol issued 20 sit commands in Robo-Pi and passed the interaction check. In Codex it issued four and failed. Opus diverged earlier on the same task. Its Robo-Pi run stopped 5.27\,m from the couch after one sit command, while its Codex run reached the couch and passed after four. The verifier thus distinguishes reaching the furniture from completing the seated interaction.

\paragraph{Additional matched effort levels for Sol.}
Table~\ref{tab:sol-harness-effort} reports each complete benchmark panel beyond medium effort. All four harnesses cover 79 tasks at both low and high effort. Robo-Pi solved 15 tasks at low effort and 27 at high, compared with 23 and 32 for Codex. At high effort, Robo-Pi solved ten HumanCLAW tasks to four for Codex. On RoboCasa365 the ordering reversed, with nine successes for Robo-Pi and 14 for Codex.

\begin{table}[!htb]
\centering
\small
\caption{Additional reasoning effort levels for GPT-6.1 Sol on the 79 shared tasks. Each row gives the number of tasks each harness solved at the same requested effort. The Robo-Pi results use the corresponding trials from Table~\ref{tab:gemini-effort}.}
\label{tab:sol-harness-effort}
\begin{tabular*}{\efeTable{\linewidth}{0.91\linewidth}}{@{\extracolsep{\fill}}GlrF{r}F{r}rr@{}}
\toprule
\tblhead{Benchmark} & \tblhead{Effort} & \tblhead{Tasks} & \tblhead{Robo-Pi} & \tblhead{Codex} & \tblhead{Claude Code} & \tblhead{Pi} \\
\midrule
RoboDojo & low & 19 & 0 & 4 & 2 & 2 \\
 & high & 19 & 5 & 9 & 6 & 5 \\
 & xhigh & 19 & 7 & 8 & 9 & 8 \\
 & max & 19 & 9 & 11 & 9 & 10 \\
\addlinespace[3pt]
RoboCasa365 & low & 20 & 6 & 8 & 7 & 6 \\
 & high & 20 & \tblfocus{9} & \tblfocus{14} & 10 & 9 \\
\addlinespace[3pt]
HumanCLAW & low & 20 & 7 & 6 & 4 & 4 \\
 & high & 20 & \tblfocus{10} & \tblfocus{4} & 5 & 5 \\
 & xhigh & 20 & 10 & 4 & 6 & 4 \\
 & max & 20 & 11 & 8 & 5 & 9 \\
\addlinespace[3pt]
HumanoidBench & low & 20 & 2 & 5 & 4 & 2 \\
 & high & 20 & 3 & 5 & 5 & 4 \\
 & xhigh & 20 & 2 & 4 & 3 & 4 \\
 & max & 20 & 3 & 5 & 3 & 3 \\
\bottomrule
\end{tabular*}
\end{table}

\paragraph{Gemini over three effort levels.}
Table~\ref{tab:harness-79} gives the additional Gemini effort levels and the pooled resource costs. Robo-Pi used 0.43--0.68 times as many input tokens as the general-purpose harnesses.

\begin{table}[!htb]
\centering
\small
\caption{Additional Gemini effort levels on the 79 matched tasks. Table~\ref{tab:harness-medium} gives the medium results. Resource means pool all 237 trials per harness. The final column holds the cache hit rate at 88\% and prices the same input and output tokens.}
\label{tab:harness-79}
\setlength{\tabcolsep}{3pt}
\begin{tabular*}{\linewidth}{@{\extracolsep{\fill}}lrrrrF{r}rrF{r}F{r}@{\tblendpad}}
\toprule
 & \multicolumn{2}{c}{\tblhead{Solved}} & \multicolumn{4}{c}{\tblhead{Mean per trial}} &  & \multicolumn{2}{c}{\tblhead{Cost (\$)}} \\
\cmidrule(lr){2-3}\cmidrule(lr){4-7}\cmidrule(l){9-10}
\tblhead{Harness} & \tblhead{Low} & \tblhead{High} & \tblhead{Requests} & \tblhead{Delay (min)} & \tblhead{Input (M)} & \tblhead{Output (k)} & \tblhead{Cache (\%)} & \tblhead{Logged} & \tblhead{At 88\%} \\
\midrule
\tblfocus{Robo-Pi}     & 18 & 25 & 69.3 & 40.5 & \tblfocus{3.76} & 64.2 & 35.7 & \tblfocus{5.61} & \tblfocus{1.87} \\
Codex       & 21 & 23 & 96.8 & 41.3 & 8.80 & 74.2 & 88.2 & 3.59 & 3.63 \\
Claude Code & 21 & 18 & 67.8 & 35.7 & 6.06 & 67.1 & 82.7 & 3.27 & 2.66 \\
Pi          & 21 & 14 & 75.8 & 44.1 & 5.55 & 57.5 & 88.0 & 2.40 & 2.40 \\
\bottomrule
\end{tabular*}
\end{table}

On these 237 trials per harness, Robo-Pi viewed a median of 14 images per trial, compared with 36--46 for the general-purpose agents. Its median first action came later (9.5 minutes, against 3.5--4.9), but it finished earlier than Codex and Pi (43 minutes, against 47 and 52). In the subset with first-action times on both sides, Robo-Pi was the later starter in 54 of 69 comparisons that it won. Figure~\ref{fig:harness-profile} gives the full trace profile.

\begin{figure}[!htb]
  \centering
  \begin{tikzpicture}[lab/.style={font=\figLabel\bfseries, text=figInk, anchor=west, inner sep=2bp, fill=white}]
  \begin{groupplot}[
    group style={group size=4 by 1, horizontal sep=15bp, yticklabels at=edge left},
    scale only axis, width=.189\linewidth, height=64bp,
    xbar, /pgf/bar width=8.5bp, xmin=0,
    ymin=0.4, ymax=4.6, ytick={1,2,3,4}, yticklabels={\textcolor{figPi}{Pi},\textcolor{figClaude}{Claude Code},
      \textcolor{figCodex}{Codex},\textcolor{figRobo}{Robo-Pi}},
    yticklabel style={font=\figLabel\bfseries},
    xticklabel style={font=\figLabel,text=figMuted},
    xticklabel={\pgfmathprintnumber[assume math mode=true]{\tick}},
    axis lines*=left, axis line style={figRule,line width=.5bp}, major tick style={draw=none},
    xmajorgrids, grid style={figGrid,line width=.5bp},
    title style={font=\figHeading, text=figInk, align=center, yshift=-3.75bp},
  ]
  \nextgroupplot[title={First action\\(min)\strut}, xmax=12.5, xtick={0,5,10}]
  \addplot[fill=figRobo, draw=none, bar shift=0pt] coordinates {(9.53,4)};
  \addplot[fill=figCodex, draw=none, bar shift=0pt] coordinates {(3.95,3)};
  \addplot[fill=figClaude, draw=none, bar shift=0pt] coordinates {(4.92,2)};
  \addplot[fill=figPi, draw=none, bar shift=0pt] coordinates {(3.51,1)};
  \node[lab] at (axis cs:9.53,4) {9.5}; \node[lab] at (axis cs:3.95,3) {4.0};
  \node[lab] at (axis cs:4.92,2) {4.9}; \node[lab] at (axis cs:3.51,1) {3.5};

  \nextgroupplot[title={Delay\\(min)\strut}, xmax=68, xtick={0,20,40,60}]
  \addplot[fill=figRobo, draw=none, bar shift=0pt] coordinates {(43.39,4)};
  \addplot[fill=figCodex, draw=none, bar shift=0pt] coordinates {(47.39,3)};
  \addplot[fill=figClaude, draw=none, bar shift=0pt] coordinates {(29.69,2)};
  \addplot[fill=figPi, draw=none, bar shift=0pt] coordinates {(52.48,1)};
  \node[lab] at (axis cs:43.39,4) {43}; \node[lab] at (axis cs:47.39,3) {47};
  \node[lab] at (axis cs:29.69,2) {30}; \node[lab] at (axis cs:52.48,1) {52};

  \nextgroupplot[title={Model turns\\per trial\strut}, xmax=122, xtick={0,50,100}]
  \addplot[fill=figRobo, draw=none, bar shift=0pt] coordinates {(61,4)};
  \addplot[fill=figCodex, draw=none, bar shift=0pt] coordinates {(93,3)};
  \addplot[fill=figClaude, draw=none, bar shift=0pt] coordinates {(62,2)};
  \addplot[fill=figPi, draw=none, bar shift=0pt] coordinates {(74,1)};
  \node[lab] at (axis cs:61,4) {61}; \node[lab] at (axis cs:93,3) {93};
  \node[lab] at (axis cs:62,2) {62}; \node[lab] at (axis cs:74,1) {74};

  \nextgroupplot[title={Images\\per trial\strut}, xmax=60, xtick={0,20,40}]
  \addplot[fill=figRobo, draw=none, bar shift=0pt] coordinates {(14,4)};
  \addplot[fill=figCodex, draw=none, bar shift=0pt] coordinates {(46,3)};
  \addplot[fill=figClaude, draw=none, bar shift=0pt] coordinates {(36,2)};
  \addplot[fill=figPi, draw=none, bar shift=0pt] coordinates {(44,1)};
  \node[lab] at (axis cs:14,4) {14}; \node[lab] at (axis cs:46,3) {46};
  \node[lab] at (axis cs:36,2) {36}; \node[lab] at (axis cs:44,1) {44};
  \end{groupplot}
  \end{tikzpicture}
  \caption{Medians over 237 Gemini 4 Argon trials per harness on 79 matched tasks. Robo-Pi starts acting later but uses fewer model turns and views fewer images. Claude Code has the shortest delay, largely because many of its trials end early.}
  \label{fig:harness-profile}
\end{figure}

Among trials that failed before timeout, the final message claimed success in 10.6\% of cases for Robo-Pi, 13.2\% for Pi, 6.3\% for Codex, and 11.0\% for Claude Code. Some claims followed two failed checks.

Across pairings with the three general-purpose harnesses, 132 Gemini task--effort outcomes differed. In a stratified trace sample, both sides used the same method in 53 of 60 pairs, often combining depth back-projection with inverse kinematics. Among the 77 pairs that Robo-Pi won, the other agent timed out in 39, ended in a wrong state in 30, and never acted in eight. All eight were Claude Code trials in which a summary of next steps ended the episode. A truncated response stream ended 19 of Robo-Pi's 55 losses (Figure~\ref{fig:discordant}). Excluding those 19 pairs leaves 77 wins and 36 losses for Robo-Pi ($p<0.001$). Appendix~\ref{app:cases} follows seven individual Gemini comparisons.

\begin{figure}[!htb]
  \centering
  \begin{tikzpicture}
  \begin{axis}[
    scale only axis, width=.769\linewidth, height=59bp,
    xbar stacked, /pgf/bar width=16bp, xmin=0, xmax=82, xtick={0,10,...,80},
    ymin=0.4, ymax=2.6, ytick={1,2},
    yticklabels={{General harness wins},{\textcolor{figRobo}{Robo-Pi} wins}},
    yticklabel style={font=\figLabel,text=figInk,align=right},
    xticklabel style={font=\figLabel,text=figMuted},
    xticklabel={\pgfmathprintnumber[assume math mode=true]{\tick}},
    label style={font=\figLabel,text=figLabel},
    xlabel={Task\textendash effort pairs},
    axis lines*=left, axis line style={figRule,line width=.5bp}, major tick style={draw=none},
    xmajorgrids, grid style={figGrid,line width=.5bp},
    point meta=explicit symbolic,
    nodes near coords, nodes near coords align={center},
    every node near coord/.append style={font=\figLabel\bfseries,text=white},
    legend style={font=\figLabel,text=figInk,draw=none,fill=none,
      legend columns=4,at={(.37,1.03)},anchor=south,
      /tikz/every even column/.append style={column sep=8bp}},
    area legend]
  \addplot[fill=figTimeout, draw=white, line width=0.6pt] coordinates {(15,1) [15] (39,2) [39]};
  \addplot[fill=figWrong, draw=white, line width=0.6pt] coordinates {(21,1) [21] (30,2) [30]};
  \addplot[fill=figTruncated, draw=white, line width=0.6pt] coordinates {(19,1) [19] (0,2) []};
  \addplot[fill=figIdle, draw=white, line width=0.6pt, every node near coord/.append style={text=figInk}] coordinates {(0,1) [] (8,2) [8]};
  \legend{Timed out, Wrong final state, Truncated response, Never acted}
  \end{axis}
  \end{tikzpicture}
  \caption{The bars show why the other harness failed in the 132 pairs where only one harness succeeded. We paired Robo-Pi with each of three general-purpose harnesses on 79 tasks at three effort levels with Gemini 4 Argon. A truncated model response ended without a finish reason.}
  \label{fig:discordant}
\end{figure}
\FloatBarrier

\paragraph{Variation among general-purpose harnesses.}
\comparisonRef{model-harness} crosses the three models and three general-purpose harnesses at low, medium and high effort. For every model, Codex solved the most tasks and Pi the fewest across those three efforts. Task identity explains 45.1\% of the variance in trial success, compared with 0.48\% for harness, 0.43\% for effort and 0.12\% for model. Twenty-three tasks failed in all 27 configurations and one succeeded in all of them. Looking across all recorded effort levels (three for Gemini, five each for Sol and Opus), the verdict differed between harnesses for 324 of 1{,}027 model--effort--task combinations (32\%).

\begin{figure}[H]
  \centering
  \includegraphics[width=\linewidth]{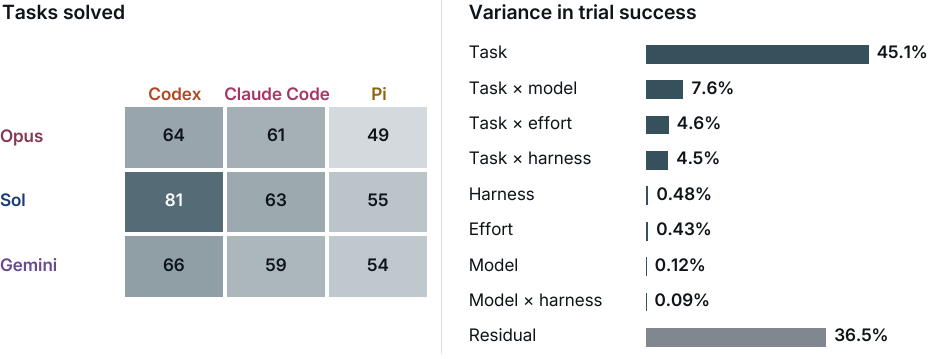}
  \caption{Codex solved the most tasks with each model. Each count pools 237 trials on 79 tasks at low, medium and high effort. The right panel shows the share of variance in success explained by each term in a factorial model of all 2,133 trials.}
  \label{fig:model-harness}
\end{figure}

\section{Tool Descriptions}
\label{app:tool-descriptions}

In an early experiment on HumanCLAW, we rewrote the descriptions of two tools to state their physical effect. The Sit description gained the note that one call moves for only about 0.5\,s and may not complete sitting down, and the Stop description now states that it submits the current pose as the final pose and ends the episode. \comparisonRef{tool-descriptions} reports the outcome with GPT-6 Astra in Codex and in Pi. Success on interaction tasks rose from below 5\% to above 34\% in both harnesses, and episodes in which the agent sat once and then stopped nearly disappeared. For comparison, raising Pi's reasoning effort from medium to xhigh after the change added 10.0 percentage points, and the two harnesses differed by less than one point. The comparison is before and after rather than randomized, and both descriptions changed together.

\begin{figure}[H]
  \centering
  \includegraphics[width=\linewidth]{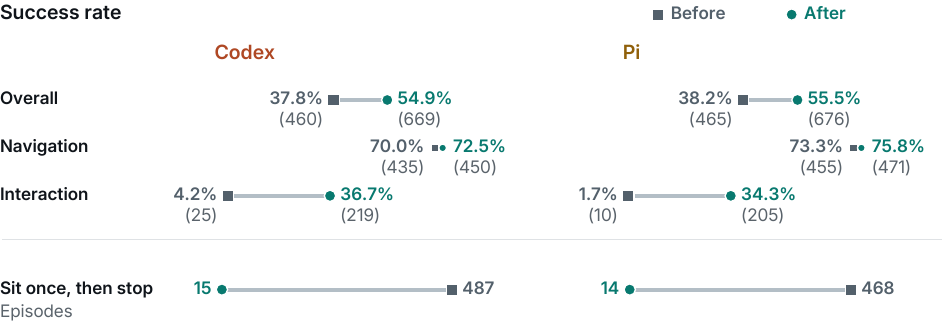}
  \caption{GPT-6 Astra on 621 navigation and 597 interaction tasks in HumanCLAW. Parentheses give counts of solved tasks. Both Sit and Stop descriptions changed between successive runs without random assignment.}
  \label{fig:tool-descriptions}
\end{figure}

\section{Case Studies}
\label{app:cases}

Each case pairs two Gemini 4 Argon trials on the same task. Robo-Pi alone solved four tasks, the general-purpose harness alone solved three, and both solved the shirt-folding task. Figure~\ref{fig:appendix-cases} shows final frames from two of the seven pairs with different outcomes.

\paragraph{sit-couch-i98 (HumanCLAW, low effort; Robo-Pi wins against Claude Code).}
Robo-Pi lowered the body in three steps and stopped only after the pelvis had dropped by less than 3\,cm between steps, and the trial succeeded. Claude Code sent the squat and the stop in one call, received a failed verdict, and still reported completion. Across all Gemini sitting trials, those that bundled the squat and the stop into one call succeeded in 32\% of cases (40 of 125), compared with 55\% (50 of 91) when the two were sent separately; this is an association, not a controlled comparison.

\paragraph{retrieve-meat (RoboCasa365, medium effort; Robo-Pi wins against Claude Code).}
Claude Code read the cameras and calibrated forward kinematics, then ended its turn with a summary whose last item was to write an inverse-kinematics solver. The harness treated the end of the turn as the end of the task, and the trial stopped after 3.4 minutes with no action executed (Figure~\panelref{fig:appendix-cases}{a}). Robo-Pi solved the task with 916 actions in 27.0 minutes (Figure~\panelref{fig:appendix-cases}{b}).

\kitchenCases

\paragraph{put-bottles-into-dustbin (RoboDojo, medium effort; Robo-Pi wins against Claude Code).}
At turn 58, Robo-Pi's program read a left-gripper opening of 0.1852 after a grasp, recognized that the gripper had closed on air, and grasped again before succeeding. Claude Code finished at step 188 of 700 with the bottle still on the floor.

\paragraph{make-ice-lemonade (RoboCasa365, high effort; Robo-Pi wins against Codex).}
Before moving, Robo-Pi checked at turn 56 the largest $y$ coordinate of every Panda link against the open fridge door. Codex clipped the fridge door at turn 109 and knocked the lemon wedge to the floor.

\paragraph{insert-key (RoboDojo, low effort; Robo-Pi loses to Pi).}
Robo-Pi spent about 18 minutes in a single model turn and submitted only one block of actions in the hour. Pi split the task into eight segments and checked the camera after each, and it succeeded.

\paragraph{oven-broil-fish (RoboCasa365, medium effort; Robo-Pi loses to Pi).}
Robo-Pi computed inverse kinematics for the handle of the countertop toaster, which it had taken for the built-in oven (Figure~\panelref{fig:appendix-cases}{c}), and its response stream was truncated at turn 60, ending the trial after 30.7 minutes. Pi had separated the two appliances by turn 11. In the pairs that a general-purpose harness won, the winner viewed about 3.5 times as many images as Robo-Pi (median 42 against 12; more in 51 of 55 pairs).

\paragraph{pour-liquid (RoboDojo, high effort; Robo-Pi loses to Codex).}
After a spill, Robo-Pi spent about 20 minutes repositioning. At turn 83 it reported that 90.5\% of the puddle lay inside an 11.6 by 10.4\,cm box and finished, optimizing a proxy for the task rather than the task itself. Codex grasped the bottle again and succeeded.

\paragraph{fold-clothes (RoboDojo, high effort).}
The two arms must fold the sleeves across the chest and lift the hem to the shoulders. Figure~\ref{fig:case-fold-clothes} shows how Gemini located the shirt in each harness. In Antigravity, its mapping script combined 79,766 surface points from the head and two wrist cameras. In Robo-Pi, a later cell reused the projection tool to check whether the left gripper had caught the fabric. It measured a 6.6\,cm rise in the sleeve.

\input{figures/case_fold_clothes}
 }
\makeatother
\inputFullAppendix
\section{Additional Evidence for Robot Harness Design}
\label{app:harness-analysis}

\begin{revisionblock}
This section connects the four demands in Section~\ref{sec:harness-analysis} to the reported measurements and states what each comparison can establish. The examples motivate the framework; they are not additional trials.

\subsection{Environment Timing and Control Traces}
\label{app:analysis-time}

The full suite contains 169 Standard and 11 Realtime instances per model. Ten HumanoidBench tasks occur in both modes. Across eight models, 67 of the 80 matched outcomes failed in both modes, ten succeeded in both, and three changed from success in Standard to failure in Realtime. This small matched set does not establish a general advantage for asynchronous execution. In Gemini's 180-trial full-suite control, only three trials called the built-in \texttt{run\_episode}; Realtime agents often launched their own trajectory scripts instead (Appendix~\ref{app:repl-usage}). Built-in controller usage alone therefore does not count all programmatic control loops.

\subsection{Recovery Costs and Irreversible Outcomes}
\label{app:analysis-recovery}

On the EmbodiedSWE block tower, Sol dislodged two blocks as the hand withdrew. It ran its measurement functions on a fresh RGB-D view and rebuilt the tower without a reset. On the DexHandExam ring binder, Sol returned to an earlier state by replaying recorded joint targets after a simulator reset. It could then revise the closing motion while leaving both pages on the rings. The cases illustrate two ways to recover from a failed motion. We did not vary reversibility as an experimental factor.

\subsection{Task Verification and Termination}
\label{app:analysis-verification}

Appendix~\ref{app:model-harness} pools Gemini comparisons with three general-purpose harnesses over three effort levels. Among 132 discordant pairs, Robo-Pi won 77 and lost 55; response truncation ended 19 of those 55 losses. These are pooled pair counts, not losses against Codex alone. Claude Code ended 20 of its 237 Gemini trials before any robot action. The couch instance 124 comparison separately shows why reaching a target and completing the requested interaction require different checks. These observations establish failure modes; they do not measure the benefit of a repaired stopping or resumption policy.

\subsection{Interface Overhead and Tool Usage}
\label{app:analysis-budget}

The Astra comparison with a shared 20-image cap controls the maximum image count, not every aspect of context construction. Appendix~\ref{app:model-harness} estimates repeated instruction and tool overhead by subtracting the task text from the first request and multiplying by the number of completed requests. The estimate assumes that this context remains fixed; exact per-request decomposition would be required to measure changing prefixes. The systems also differ in cached and uncached input. Input-token reductions therefore cannot be treated as direct measurements of inference compute or monetary savings.

Gemini reused earlier variables in 90\% of cells and called earlier functions in 125 of 180 trials (Table~\ref{tab:repl-usage}). These counts establish use of the persistent workspace, but a matched stateless variant is needed to isolate its effect. Similarly, general-skills removal changes the available index, retrieval operation, and consultation rule together. The analysis uses these results to identify useful services and open mechanisms, without attributing their combined effect to one untested design choice.
\end{revisionblock}

\end{document}